\pdfoutput=1
\documentclass{article}
\usepackage{preprint,times}
\usepackage[T1]{fontenc}
\usepackage{hyperref}
\usepackage{booktabs}
\usepackage{amsmath}
\usepackage{amssymb}
\usepackage{microtype}
\usepackage{xcolor}
\usepackage{graphicx}
\usepackage{tikz}
\usepackage{caption}
\usepackage{array}
\usepackage{placeins}
\usepackage{flafter}
\usepackage{wrapfig}
\usepackage{needspace}

\newcommand{\datasetname}{\textsc{AlphaElements}}
\newcommand{\methodentry}[2]{#1\hfill\mbox{\citeyearpar{#2}}}
\definecolor{checkgreen}{RGB}{0,150,70}
\newcommand{\yes}{\textcolor{checkgreen}{\checkmark}}
\DeclareRobustCommand{\secref}[1]{%
    \unskip\nobreakspace(\hyperref[#1]{\S\,\ref*{#1}})}

\title{BRAVER: Animating RGB References into\\
Reusable RGBA Videos}

\author{%
  Mingwei Li$^{1,2}$\qquad Shuning Chang$^{2}$\qquad Yi Yang$^{1}$\\
  $^{1}$Zhejiang University\qquad $^{2}$ByteDance Inc.\\
  Project page: \url{https://longxiang-ai.github.io/BRAVER}
}

\begin{document}

\maketitle

\begin{figure}[!ht]
\centering
\includegraphics[width=\linewidth,trim=0.5bp 0bp 1.4bp 0bp,clip]{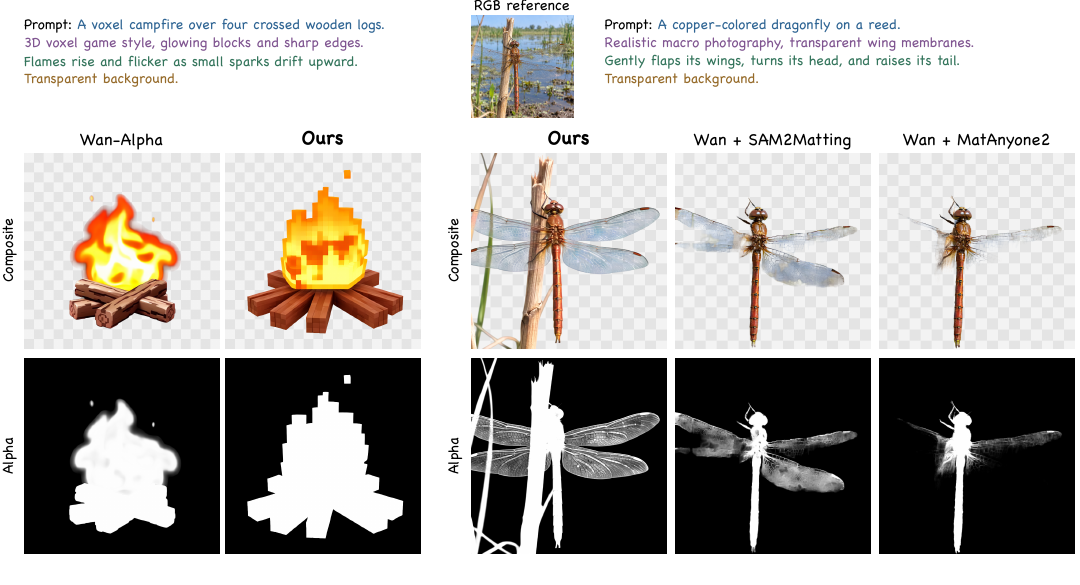}
\vspace{-6mm}
\caption{\textbf{Text- and RGB-guided RGBA video generation.}
Left: a text-generated voxel campfire compared with Wan-Alpha.
Right: the intended asset includes the dragonfly, reeds, and fine stems;
the RGB-generation-plus-matting baselines produce inaccurate alpha mattes
for the translucent wings.
Selected frames show checkerboard composites above their corresponding alpha mattes.
Translated, abbreviated prompts
color-code subject, style, motion, and canvas.
\secref{sec:task}}
\end{figure}

\FloatBarrier

\begin{abstract}
Creating reusable RGBA animations from RGB references requires preserving
the intended foreground and its transparency while separating it from
the surrounding background.
We introduce BRAVER, to our knowledge the first unified framework
for text-conditioned RGBA generation, RGB-image-guided animation, and
foreground extraction from RGB videos without input mattes.
We propose region-aware alpha supervision that combines opaque-core
gradient regularization with Fine-grained Alpha Detail Enhancement
(FADE) to suppress opacity artifacts while preserving fine boundaries
and graded translucency.
A pretrained video prior is adapted to this RGBA representation through
shared adaptation and task modulation.
Background-diverse reference training pairs composited RGB inputs with
their original RGBA targets, encouraging foreground preservation across
varying backgrounds without a separate output-matting stage.
We curate \datasetname{}, with approximately 240K videos for reconstruction
training and a 60K-pair video--text subset for conditional generation.
Our VAE improves reconstruction PSNR over Wan-Alpha, and BRAVER leads the
evaluated baselines on most text- and image-conditioned metrics.
A direct alpha evaluation on 300 text prompts finds edge defects in 2.3\% of
its outputs, versus 20.3\% for RGB generation followed by matting, and on
500 video cases it reduces alpha MAD by 66.9\% and background leakage by
65.5\% over the best baseline.
\end{abstract}

\section{Introduction}
\label{sec:intro}

Advances in image and video generation have opened new possibilities for
creating visual effects, animated stickers, and other digital
assets~\citep{esser2024scaling,wan2025wan,cogvideox,liu2025vfxcreator}.
For these applications, however, a visually convincing RGB video is not
the final product. Creators need foreground animations that can be placed
into different scenes without carrying over their original backgrounds.
This requires generating both foreground color and a temporally coherent
alpha channel, including fine boundaries and partial transparency.
The goal is therefore to produce \textbf{reusable RGBA video assets}.

Existing approaches pursue this goal through post-hoc decomposition or
native RGBA generation. Generating RGB video and then applying
matting~\citep{MatAnyone,yang2025matanyone2,shen2026sam2matting} adds a
separate inference stage; methods that require a user-supplied mask also
introduce manual preparation. Automatic mask initialization reduces this
burden, while recovering translucent structures and foreground colors
from mixed RGB pixels remains challenging. Native RGBA
generation~\citep{wang2025transpixeler,chen2025transanimate,wan_alpha}
offers a direct alternative, learning foreground appearance and transparency
together without a separate matting stage. These advances establish a
foundation for transparent-asset creation. For reusable assets, an important
remaining goal is reliable local opacity: maintaining opaque interiors,
preserving graded translucency, and keeping empty regions clear throughout
the animation.

Reusable assets should also preserve the creator's visual intent.
Creative work often begins with a reference image or an existing clip,
which conveys appearance and motion without translating every detail into
text. An RGB image serves as an \textbf{appearance anchor} for animation,
whether drawn from existing material or produced by an image
generator~\citep{podell2024sdxl,esser2024scaling}. An RGB video instead
provides a foreground sequence to extract as RGBA while preserving its
observed motion and temporal alignment. Text specifies content and guides
generation, complementing these visual inputs.
Visual-reference extensions have been explored in transparent-video
generation~\citep{wang2025transpixeler,chen2025transanimate}.
Building on this progress, we seek a single RGBA generator that accepts
text, RGB images, or RGB videos, without requiring users to prepare an
alpha matte for visual inputs.

Reusing an asset across scenes requires preserving its foreground color
and opacity structure when the background changes. This is particularly
challenging at fine boundaries and in translucent regions, where visible
RGB colors combine contributions from both the
subject and its surroundings. Visual references thus contain both the
appearance and motion to preserve and the background to leave behind.
The RGBA representation must retain this opacity structure, while visual
conditioning must preserve foreground evidence without copying the
background. Together, these requirements support \textbf{preserving the
intended asset independently of its reference background}.

We introduce BRAVER, a unified model for text-, image-, and
video-conditioned RGBA generation, denoted T2RGBA, I2RGBA, and V2RGBA.
BRAVER combines a pretrained video prior~\citep{wan2025wan} with a
compact RGBA autoencoder. Its reconstruction objective is supplemented by
opaque-core supervision and Fine-grained Alpha Detail Enhancement (FADE),
which supervises boundary and translucent regions. We first adapt the video prior to
text-conditioned RGBA generation, then introduce image and video inputs
through shared adaptation and task modulation. Images guide appearance
during animation; videos guide aligned foreground extraction.
For visual-conditioning training, we
composite training assets over varied backgrounds while keeping the
original RGBA videos as targets. We call this strategy
Decoupling Background from Asset References (DEBAR).
Supervision identifies the asset to recover from each composite.
The resulting framework accepts ordinary
RGB references without an input matte or a separate output-matting stage.

To support this learning, we curate \datasetname{}, a collection of
Internet-sourced RGBA video assets spanning animated stickers, motion
graphics, and visual effects. Its reconstruction training set contains
approximately 240K videos, with a prompt-qualified generation training
subset of approximately 60K video--text pairs. These data support learning
both transparency reconstruction and conditional generation.
BRAVER's VAE improves alpha and premultiplied-RGB reconstruction
PSNR by 0.905 and 1.386 dB, respectively, over
Wan-Alpha~\citep{wan_alpha}.
BRAVER leads the evaluated baselines on four of five text-conditioned
metrics and all three image-conditioned metrics.
On 500 V2RGBA cases, it reduces alpha MAD by 66.9\% and background
leakage by 65.5\% relative to the best baseline for each metric.
These results demonstrate gains in both generation quality and
cross-background compositing fidelity.
Because generated assets have no unique ground-truth alpha, we also evaluate
alpha directly for five defect types; on 300 text prompts, BRAVER's edge
defect rate is 2.3\%, versus 20.3\% for RGB generation followed by
matting. Joint training matches or improves each task over its single-task
counterpart.

Our contributions can be summarized as follows:
\begin{enumerate}
    \item \textbf{Transparency-aware RGBA reconstruction.}
    We introduce region-aware alpha supervision that combines opaque-core
    gradient regularization with FADE to suppress opacity artifacts and
    preserve fine transparency details, improving both alpha and
    premultiplied-RGB reconstruction.
    \item \textbf{Unified, matte-free RGBA generation.}
    To our knowledge, we present the first unified framework for
    text-to-RGBA generation, RGB-image-guided animation, and RGB-video
    foreground extraction without input mattes. Through DEBAR,
    we learn foreground-preserving conditioning across varying
    reference backgrounds.
    \item \textbf{Dataset and performance.}
    We curate \datasetname{}, comprising approximately 240K RGBA videos
    and a 60K-pair video--text subset. BRAVER outperforms most
    baselines on reconstruction, generation, and compositing metrics,
    and on a direct five-dimensional alpha defect evaluation.
\end{enumerate}

\section{Related Work}
\label{sec:related}

\begingroup
\makeatletter\@afterindenttrue\makeatother
\setlength{\intextsep}{4pt}
\setlength{\columnsep}{10pt}
\begin{wraptable}{r}{0.50\textwidth}
\vspace{-5.4pt}
\centering
\captionsetup{justification=raggedright,singlelinecheck=false,skip=4pt}
\caption{\textbf{Supported tasks and input requirements.}
All methods output RGBA video without an input matte; rows follow publication
year and include task-specific variants.
\yes: reported; ---: not reported; Ann.: announced but unreleased;
RGBA: requires an RGBA image as input.
\textsuperscript{\dag}: code not publicly released.
\secref{sec:related}}
\label{tab:tasks}
\footnotesize
\setlength{\tabcolsep}{2pt}
\renewcommand{\arraystretch}{1.08}
\begin{tabular*}{\linewidth}{@{\extracolsep{\fill}}>{\raggedright\arraybackslash}p{0.46\linewidth}ccc@{}}
\toprule
& \multicolumn{3}{c}{Condition} \\
\cmidrule(l){2-4}
Method & Text & \shortstack{RGB\\image} & \shortstack{RGB\\video} \\
\midrule
\methodentry{TransPixeler}{wang2025transpixeler} & \yes & Ann. & --- \\
\methodentry{LayerFlow}{ji2025layerflow} & \yes & --- & \yes \\
\methodentry{TransAnimate\textsuperscript{\dag}}{chen2025transanimate} & \yes & \yes & --- \\
\methodentry{Wan-Alpha}{wan_alpha} & \yes & Ann. & --- \\
\methodentry{Wan-Alpha++}{dong2026wanalphapp} & \yes & RGBA & --- \\
\midrule
\textbf{BRAVER} & \yes & \yes & \yes \\
\bottomrule
\end{tabular*}
\end{wraptable}

\noindent\textbf{Native transparent and layered generation.}
Transparent image generation uses latent offsets~\citep{LayerDiffuse},
alpha-aware autoencoding~\citep{alphavae}, training-free
sampling~\citep{quattrini2024alfie,TKG-DM}, and layered synthesis or
decomposition supported by dedicated
datasets~\citep{zhang2023text2layer,huang2024layerdiff,tudosiu2024mulan,pu2025art,chen2025prismlayers,DreamLayer,huang2025psdiffusion,kang2025layeringdiff,yang2025generative,yin2025qwenimagelayered}.
For video, TransPixeler pairs RGB and alpha tokens~\citep{wang2025transpixeler},
while TransAnimate extends LayerDiffuse with AnimateDiff motion
modules~\citep{chen2025transanimate,AnimateDiff}.
Other approaches learn native RGBA video
representations~\citep{wan_alpha,TransVDM,layeranimate,ILDiff,ji2025layerflow}
or generate multiple layers~\citep{li2025layert2v,han2026trilayer}.
Visual-effect generators instead produce flattened RGB
clips~\citep{liu2025vfxcreator,mao2025omnieffects,li2025vfxmaster}.
BRAVER uses one compact RGBA target sequence; Table~\ref{tab:tasks}
compares supported inputs.
\par\endgroup

\begin{figure}[!t]
\centering
\includegraphics[width=\linewidth,trim=8bp 0bp 8bp 0bp,clip]{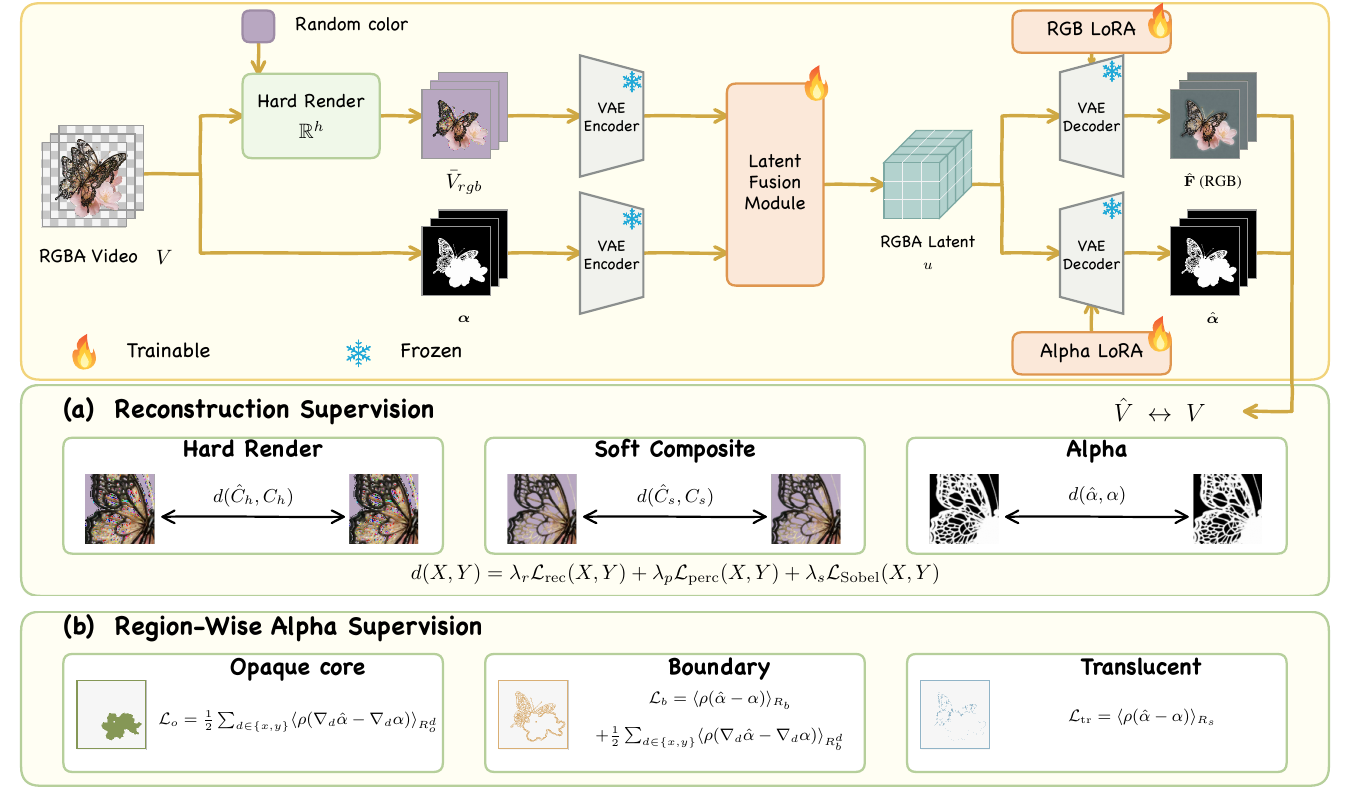}
\caption{\textbf{RGBA VAE training.}
Our RGBA VAE separately encodes RGB and alpha with a shared frozen
encoder. A trainable latent-fusion block combines their features into
a compact RGBA latent, from which trainable decoder adapters reconstruct
foreground color and transparency.
Panel (a) illustrates paired reconstruction comparisons: $C_h$ and $C_s$
denote hard-rendered and soft-composited RGB; hats denote predictions.
All three comparisons illustrate the same translucent-wing crop.
The comparison $d$ combines
reconstruction, perceptual, and Sobel terms with symbolic weights.
Regional supervision compares alpha values and spatial gradients on
ground-truth masks. $F$ denotes foreground RGB.
\secref{sec:vae}}
\label{fig:vae}
\end{figure}

\noindent\textbf{RGB-conditioned transparent video.}
TransPixeler describes an I2V extension with optional alpha input,
but its official I2V weights remain unreleased~\citep{wang2025transpixeler};
TransAnimate uses RGB-only SparseCtrl signals~\citep{chen2025transanimate}.
TransText animates glyph references with binary structural
guidance~\citep{zhang2026transtext}. Concurrent work targets game
assets~\citep{li2026visibilityrouted}.
Wan-Alpha++ extends Wan-Alpha~\citep{wan_alpha} to
image-conditioned generation, animating a user-provided RGBA image with a
separate image-to-video backbone~\citep{dong2026wanalphapp}; BRAVER instead
takes an ordinary RGB reference, with no alpha channel, and serves text, image,
and video conditions with one model. RGB sticker animation lacks alpha
output~\citep{yan2024animatedstickers,sinha2023texttosticker,yuan2024vsd2m,yuan2025rdtf}.
BRAVER addresses background ambiguity in ordinary RGB references by training
on background-composited conditions paired with the original RGBA assets.

\noindent\textbf{Reference-conditioned video, insertion, and matting.}
Video models condition on a key
frame~\citep{blattmann2023stablevideo,xing2023dynamicrafter,cogvideox,wan2025wan},
subject identity~\citep{yuan2024consisid,liu2025phantom,jiang2025vace,fei2025skyreelsa2,hu2025hunyuancustom,deng2025magref},
or insert subjects into a target
scene~\citep{tu2025videoanydoor,zhuang2025getinvideo,yang2025gencompositor,kara2025splitmerge}.
Image generators further support instance-level attribute
control~\citep{zhou2025dreamrenderer} and simultaneous alignment with text and
spatial conditions~\citep{zhou2026bidedpo}.
Such RGB outputs require decomposition for transparent reuse.
Building on alpha compositing~\citep{porter1984compositing,smith1996bluescreen},
image matting uses trimaps or priors~\citep{chuang2001bayesian,levin2008closedform,xu2017deep},
clean backgrounds~\citep{sengupta2020background}, or trimap-free and promptable
models~\citep{ke2022modnet,yao2024vitmatte,li2023mattinganything}.
Video matting estimates temporally coherent
alpha~\citep{lin2021real,lin2022rvm,MatAnyone,yang2025matanyone2,ge2025generativevideomatting,lim2026videomama,shen2026sam2matting};
omnimatte decomposition also recovers object
effects~\citep{lu2021omnimatte,kasten2021layered,lin2023omnimatterf,lee2025generativeomnimatte,samuel2025omnimattezero,hu2025easyomnimatte}.
Generative priors also support surface-normal estimation for transparent
objects~\citep{li2026transnormal,li2026transnormal2}.
Generation followed by matting must recover both foreground color and alpha
from mixed RGB pixels. BRAVER predicts them jointly under RGBA supervision,
including translucent regions and fine boundaries.

\begin{figure}[!t]
\centering
\includegraphics[width=\linewidth]{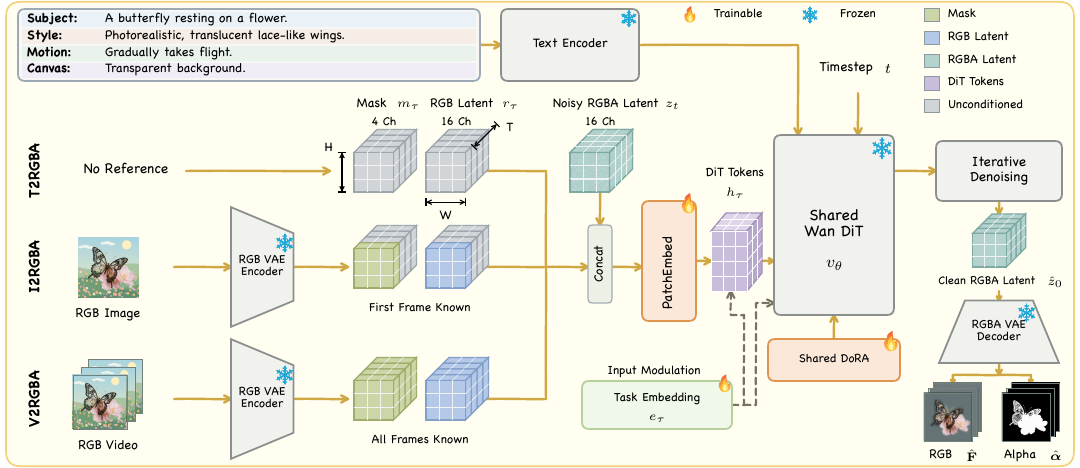}
\caption{\textbf{Unified text-, image-, and video-conditioned RGBA generation.}
Ordinary RGB references enter without prior matting. Temporal masks mark
no reference, a known first frame, or a known clip. Shared PatchEmbed and
task modulation feed the Wan DiT; iterative denoising and the RGBA VAE
decoder produce foreground and alpha videos
(Eqs.~\ref{eq:input}--\ref{eq:dit}).
PatchEmbed is partially trainable: its condition projection is trained,
while its noisy-latent projection remains frozen.
Reference-background construction is shown separately in
Figure~\ref{fig:debar}.
\secref{sec:dit}}
\label{fig:pipeline}
\end{figure}

\section{Method}

\subsection{Task Formulation}
\label{sec:task}

\noindent\textbf{Input and output.}
Let $c$ be a text specification for the animation and $\tau$ the task.
The visual condition $x$ is absent for T2RGBA, an ordinary RGB image for
I2RGBA, or an RGB video for V2RGBA. All tasks predict the same output:
\begin{equation}
    y=(\mathbf{F},\boldsymbol{\alpha})
    \sim p_\theta(y\mid c,x,\tau),
\end{equation}
where $\mathbf{F}$ is straight foreground RGB and $\boldsymbol{\alpha}$ is
alpha. Visual inputs contain their original backgrounds and require no
user-provided matte. Images constrain appearance; videos additionally provide
temporal evidence. The video-conditioned training task is aligned RGB-to-RGBA
conversion of the foreground sequence.

\subsection{RGBA Autoencoder}
\label{sec:vae}

The RGBA autoencoder defines the representation used by the video generator.
Following Wan-Alpha~\citep{wan_alpha}, it encodes foreground RGB and alpha into
one 16-channel latent at each spatiotemporal location
(Figure~\ref{fig:vae}). We retain this architecture and train it with
reconstruction and region-wise alpha supervision.

The frozen encoder is shared across RGB and alpha calls; we train the
latent-fusion module and decoder adapters. The base objective
$\mathcal L_{\mathrm{base}}$ combines reconstruction, perceptual, and Sobel
losses on hard-rendered RGB, soft-composited RGB, and alpha.

\noindent\textbf{Region-wise alpha supervision.}
We distinguish opaque interiors $R_o$, boundary bands $R_b$, and
intrinsically translucent regions $R_s$ using ground-truth alpha.
Let $e=\hat\alpha-\alpha$ and let
$\langle\rho(e)\rangle_R$ denote the region-normalized Charbonnier error
averaged over samples. In opaque interiors, we penalize spatial-gradient
errors to suppress spurious alpha texture:
\begin{equation}
 \mathcal L_o=\tfrac12\sum_{d\in\{x,y\}}
 \langle\rho(\nabla_d e)\rangle_{R_o^d},
\end{equation}
where $\nabla_d$ is a spatial finite difference and $R_o^d$ contains edges
whose two endpoints lie in the opaque core. Alpha values remain supervised
by $\mathcal L_{\mathrm{base}}$.

\noindent\textbf{Fine-grained alpha detail enhancement.}
FADE complements opaque-core supervision with boundary and translucent
terms:
\begin{equation}
 \mathcal L_{\mathrm{FADE}}=\lambda_b\langle\rho(e)\rangle_{R_b}
 +\tfrac{\lambda_b}{2}\sum_{d\in\{x,y\}}\langle\rho(\nabla_d e)\rangle_{R_b^d}
 +\lambda_{\mathrm{tr}}\langle\rho(e)\rangle_{R_s}.
\end{equation}
Here $R_b^d$ contains edges with at least one endpoint in the boundary band.
The boundary terms supervise opacity and transition slopes, while the
translucent term supervises intermediate alpha values. The complete VAE
objective is
$\mathcal L_{\mathrm{base}}+\lambda_o\mathcal L_o+\mathcal L_{\mathrm{FADE}}$.
The coefficients $\lambda_o$, $\lambda_b$, and $\lambda_{\mathrm{tr}}$
weight opaque-core, boundary, and translucent supervision, respectively.

\noindent\textbf{Latent representation for generation.}
The encoder and fusion module together define $E_{\mathrm{RGBA}}$ and produce
the raw latent $u=E_{\mathrm{RGBA}}(y)$.
For DiT training, the target is $z_0=N(u)$, where $N$
applies the backbone's channel-wise latent normalization. This compact
representation carries foreground and alpha jointly and is patchified as one
video sequence. The autoencoder is trained before DiT adaptation and remains
frozen within each DiT training stage.

\subsection{Unified Conditional Diffusion Transformer}
\label{sec:dit}

With the RGBA representation fixed, we adapt the pretrained Wan DiT to predict
its denoising velocity under text, image, or video conditioning
(Figure~\ref{fig:pipeline}).

\noindent\textbf{Noisy RGBA input.}
Flow matching~\citep{lipman2023flow,liu2023rectified} interpolates between the
clean target $z_0$ and a sampled noise tensor $\epsilon$ as
$z_t=(1-t)z_0+t\epsilon$. The DiT predicts the velocity
$v^\star=\epsilon-z_0$ from $z_t$ and the task conditions.

\noindent\textbf{Condition construction.}
All tasks use the same 36-channel input projection. A frozen RGB VAE encoder
$E_{\mathrm{RGB}}$ constructs a 16-channel reference latent $r_\tau$;
a four-channel temporal mask $m_\tau$ identifies known positions.
T2RGBA sets both to zero. For I2RGBA, the RGB reference occupies the first
frame of an otherwise zero-filled pixel-space clip, which is then encoded;
the temporal mask marks only that frame as known. V2RGBA encodes the complete
reference clip and marks all frames as known.
The mask represents temporal availability, not foreground segmentation.
The projection of the concatenated 36-channel input is implemented as
\begin{equation}
 h_\tau=P_n(z_t)+P_c([m_\tau,r_\tau]),
\label{eq:input}
\end{equation}
where $P_n$ is the frozen noisy-latent projection and
$P_c$ is the trainable condition projection.

\noindent\textbf{Task modulation and shared adaptation.}
A learned task embedding $e_\tau$ modulates the resulting tokens (Input FiLM):
\begin{equation}
 h'_\tau=h_\tau+s_\tau\odot\operatorname{LN}(h_\tau)+b_\tau,
 \qquad (s_\tau,b_\tau)=W_{\mathrm{in}}e_\tau.
\end{equation}
A second projection $W_{\mathrm{AdaLN}}e_\tau$ adds task-dependent
residuals to the timestep modulation supplied to the DiT blocks.
With the frozen text encoder $E_{\mathrm{text}}$, the velocity is
\begin{equation}
 v_\theta(z_t,t,c,x,\tau)=
 \operatorname{DiT}_{\theta_0,\Delta}
 (h'_\tau,E_{\mathrm{text}}(c),t;e_\tau).
 \label{eq:dit}
\end{equation}
The shared Wan DiT~\citep{wan2025wan,peebles2023dit,chang2025sparsedit} provides the video prior.
The backbone weights $\theta_0$ remain frozen during joint adaptation.
All three tasks update the same DoRA~\citep{liu2024dora} parameters
$\Delta$, condition projection, and task-modulation parameters, following
parameter-efficient post-training~\citep{hu2022lora}.

\Needspace{19\baselineskip}
\subsection{Training}
\label{sec:training}

The VAE supplies fixed RGBA targets for DiT adaptation. We construct RGB
references from these targets for visual conditioning, then train the
generator in two stages.

\begingroup
\setlength{\intextsep}{1pt}
\setlength{\columnsep}{8pt}
\begin{wrapfigure}[14]{r}{0.35\textwidth}
\centering
\captionsetup{justification=raggedright,singlelinecheck=false,skip=2pt}
\includegraphics[width=\linewidth]{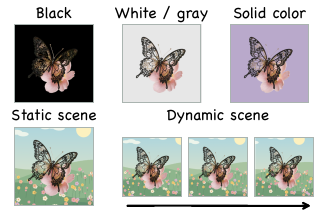}
\caption{\textbf{DEBAR backgrounds.}
One asset on varied backgrounds; a pan illustrates motion.
\secref{sec:training}}
\label{fig:debar}
\end{wrapfigure}

\noindent\textbf{Background-augmented references.}
DEBAR (\textbf{DE}coupling \textbf{B}ackground from
\textbf{A}sset \textbf{R}eferences) constructs RGB conditions by compositing
training assets over diverse backgrounds, following compositing-based
augmentation~\citep{dwibedi2017cut,ghiasi2021copypaste}.
For foreground $\mathbf F_r$, alpha $\boldsymbol\alpha_r$, and background
$B$, the linear-light composite is
\begin{equation}
 x_B=\boldsymbol{\alpha}_r\odot\mathbf{F}_r
 +(1-\boldsymbol{\alpha}_r)\odot B.
\end{equation}
I2RGBA uses the first frame of the selected window; V2RGBA uses the aligned clip.
Backgrounds include solid colors, static natural scenes, and temporally
coherent natural videos (Figure~\ref{fig:debar}). In every case the target remains the original RGBA
asset: background variation affects the condition, not the desired output.
The resulting RGB reference supplies $x$ to the condition encoder, while the
original RGBA clip supplies $z_0$ for denoising supervision.
\par\endgroup

\begin{table}[t]
\captionsetup{skip=4pt,justification=raggedright,singlelinecheck=false}
\begin{minipage}[b]{0.485\linewidth}
\caption{\textbf{VAE reconstruction evaluation.} Alpha and
premultiplied-RGB reconstruction on about 3K validation clips, with a FADE
ablation. PSNR in dB; best in bold.
\secref{sec:results}}
\label{tab:vae}
\end{minipage}\hfill
\begin{minipage}[b]{0.485\linewidth}
\caption{\textbf{Text-to-RGBA evaluation.} 100 text prompts,
white-background composites. Seed2.1 Pro rates alignment and naturalness
(1--5); VBench gives the rest.
\secref{sec:results}}
\label{tab:t2rgba}
\end{minipage}
\par\nointerlineskip
\scriptsize
\begin{minipage}[t]{0.485\linewidth}
\vspace{0pt}
\setlength{\tabcolsep}{2pt}
\renewcommand{\arraystretch}{1.08}
\begin{tabular*}{\linewidth}{@{\extracolsep{\fill}}>{\raggedright\arraybackslash}p{0.36\linewidth}ccc@{}}
\toprule
Method & PSNR $\uparrow$ & SSIM $\uparrow$ & LPIPS $\downarrow$ \\
\midrule
\multicolumn{4}{c}{\textit{Alpha}} \\
Wan-Alpha & 39.043 & 0.99585 & 0.00885 \\
BRAVER w/o FADE & 39.545 & 0.99599 & 0.00792 \\
\textbf{BRAVER} & \textbf{39.948} & \textbf{0.99668} & \textbf{0.00585} \\
\midrule
\multicolumn{4}{c}{\textit{Premultiplied RGB}} \\
Wan-Alpha & 35.557 & 0.97787 & 0.01655 \\
BRAVER w/o FADE & 35.692 & 0.97923 & 0.01542 \\
\textbf{BRAVER} & \textbf{36.943} & \textbf{0.98132} & \textbf{0.01252} \\
\bottomrule
\end{tabular*}
\end{minipage}\hfill
\begin{minipage}[t]{0.485\linewidth}
\vspace{0pt}
\setlength{\tabcolsep}{1pt}
\renewcommand{\arraystretch}{1.51}
\begin{tabular*}{\linewidth}{@{\extracolsep{\fill}}>{\raggedright\arraybackslash}p{0.38\linewidth}ccccc@{}}
\toprule
Method & \shortstack{Align.\\$\uparrow$} & \shortstack{Aesth.\\$\uparrow$} & \shortstack{Natur.\\$\uparrow$} & \shortstack{Smooth.\\$\uparrow$} & \shortstack{Flicker\\$\uparrow$} \\
\midrule
Wan2.1 + MatAnyone & 4.20 & 0.5701 & 4.82 & 0.9900 & 0.9874 \\
\midrule
Wan-Alpha & 3.90 & 0.5817 & 4.85 & \textbf{0.9930} & 0.9914 \\
LayerFlow & 2.73 & 0.4558 & 2.97 & 0.9666 & 0.9647 \\
TransPixeler & 2.77 & 0.4039 & 3.66 & 0.9830 & 0.9809 \\
\textbf{BRAVER} & \textbf{4.25} & \textbf{0.5969} & \textbf{4.87} & 0.9928 & \textbf{0.9919} \\
\bottomrule
\end{tabular*}
\end{minipage}
\end{table}

\begin{table}[t]
\captionsetup{skip=4pt,justification=raggedright,singlelinecheck=false}
\begin{minipage}[b]{0.485\linewidth}
\caption{\textbf{Matte-free image-to-RGBA.} VBench scores on 100 RGB
references; Ref.: I2V subject consistency. Baselines use automatic
first-frame masks.
\secref{sec:results}}
\label{tab:i2rgba}
\end{minipage}\hfill
\begin{minipage}[b]{0.485\linewidth}
\caption{\textbf{DiT design ablation.} Simple backgrounds use solid colors.
Ref.\ as in Table~\ref{tab:i2rgba}; $\alpha$ MAD ($\times10^3$) uses the
original 100-clip V2RGBA set.
\secref{sec:results}}
\label{tab:ablation}
\end{minipage}
\par\nointerlineskip
\begin{minipage}[t]{0.485\linewidth}
\vspace{0pt}
\fontsize{6}{7.2}\selectfont
\setlength{\tabcolsep}{1pt}
\renewcommand{\arraystretch}{1.05}
\begin{tabular*}{\linewidth}{@{\extracolsep{\fill}}>{\raggedright\arraybackslash}p{0.60\linewidth}ccc@{}}
\toprule
Method & Aesth. $\uparrow$ & Smooth. $\uparrow$ & Ref. $\uparrow$ \\
\midrule
\multicolumn{4}{c}{\textit{RGB generation + matting}} \\
\methodentry{Wan2.1-I2V + SAM2Matting}{wan2025wan,shen2026sam2matting} & 0.6004 & 0.9887 & 0.8312 \\
\methodentry{Wan2.1-I2V + MatAnyone}{wan2025wan,MatAnyone} & 0.6025 & 0.9885 & 0.8398 \\
\methodentry{Wan2.1-I2V + MatAnyone 2}{wan2025wan,yang2025matanyone2} & 0.6060 & 0.9887 & 0.8385 \\
\midrule
\multicolumn{4}{c}{\textit{Native RGBA generation}} \\
\textbf{BRAVER} & \textbf{0.6266} & \textbf{0.9948} & \textbf{0.8560} \\
\bottomrule
\end{tabular*}
\end{minipage}\hfill
\begin{minipage}[t]{0.485\linewidth}
\vspace{0pt}
\scriptsize
\setlength{\tabcolsep}{1pt}
\renewcommand{\arraystretch}{1.72}
\begin{tabular*}{\linewidth}{@{\extracolsep{\fill}}>{\raggedright\arraybackslash}p{0.34\linewidth}ccc@{}}
\toprule
Variant & \shortstack{T2RGBA\\Aesth. $\uparrow$} & \shortstack{I2RGBA\\Ref. $\uparrow$} &
\shortstack{V2RGBA\\$\alpha$ MAD $\downarrow$} \\
\midrule
Simple backgrounds & 0.5790 & 0.8528 & 322.251 \\
w/o task modulation & 0.5811 & 0.8550 & 41.524 \\
\textbf{BRAVER} & \textbf{0.5969} & \textbf{0.8560} & \textbf{31.531} \\
\bottomrule
\end{tabular*}
\end{minipage}
\end{table}

\noindent\textbf{Two-stage adaptation.}
We first adapt the pretrained Wan T2V model to RGBA targets using
DoRA and text-only flow matching. Merging these updates into the backbone
establishes a frozen RGBA video prior for the second stage. We then introduce
fresh DoRA, the visual condition projection, and task modulation for
joint T2RGBA, I2RGBA, and V2RGBA training. The condition projection is
initialized from Wan's I2V model; the noisy-latent projection retains the
merged first-stage weights.

\noindent\textbf{Training objective.}
During joint adaptation, training alternates among the three tasks, which
share the flow-matching objective
\begin{equation}
 \mathcal L_{\mathrm{FM}}=\mathbb E\left[
 w(t)\|v_\theta(z_t,t,c,x,\tau)-(\epsilon-z_0)\|_2^2\right].
\end{equation}
Text-only steps additionally regularize the prediction toward the frozen
first-stage model, which serves as a teacher evaluated with the same noisy
latent, text, and timestep:
\begin{equation}
 \mathcal L_{\mathrm{DiT}}=\mathcal L_{\mathrm{FM}}
 +0.25\,\mathbf1[\tau=\mathrm{T2RGBA}]
 \|v_\theta-\operatorname{sg}(v_{\mathrm{teacher}})\|_2^2.
\end{equation}
I2RGBA and V2RGBA use flow matching alone. Joint training uses AdamW with
learning rate $10^{-4}$ and weight decay 0.01 ($10^{-5}$ for the condition
and Input FiLM projections), sampling T2RGBA, I2RGBA, and V2RGBA at a ratio
of 10:45:45.

\noindent\textbf{Inference.}
Given text and an optional RGB reference, the sampler integrates the predicted
velocity from standard Gaussian noise to $\hat z_0$. After inverse latent normalization,
the frozen decoder produces
$(\hat{\mathbf F},\hat{\boldsymbol\alpha})
=D_{\mathrm{RGBA}}(N^{-1}(\hat z_0))$.
An external T2I model can supply the image reference without joint training.

\section{Experiments}

\subsection{Setup}
\label{sec:setup}

\noindent\textbf{Data and experimental settings.}
Training draws on VideoMatting108~\citep{zhang2021tcvom}, Deep Video Matting
(DVM)~\citep{sun2021deepvideomatting}, and VideoMatte240K~\citep{lin2021real},
together with web-collected sticker, visual-effect, and game assets curated as \datasetname{},
with asset-level deduplication and identity-level splits.
The VAE trains its latent-fusion module and rank-128 decoder adapters;
DiT adaptation uses rank-32 DoRA for T2RGBA, followed by fresh shared rank-64
DoRA for joint training with clips of at most 49 frames.
Matched DiT ablations fix the RGBA VAE,
while external generators retain their native codecs and checkpoints.
Our evaluation suite covers VAE reconstruction and text-, image-, and
video-to-RGBA generation. It comprises approximately 3K RGBA clips for VAE
reconstruction, 100 text prompts, 100 generated RGB references with animation
prompts, and 500 video-to-RGBA cases (250 stickers and 250 effects).
Text-to-RGBA is additionally evaluated on an expanded set of 300 prompts and
on a separate random set of 100 prompts sampled with three seeds.
Image-to-RGBA evaluation supplies no ground-truth input
mattes; baseline pipelines estimate their own masks when needed.
Unless noted, BRAVER samples 49 frames at $640\times640$ with the LightX2V
four-step acceleration LoRA~\citep{lightx2v}, UniPC, CFG 1, and shift 5.

\begin{figure}[tbp]
\centering
\captionsetup{skip=4pt}
\includegraphics[width=\linewidth,trim=14bp 20bp 17.3bp 5bp,clip]{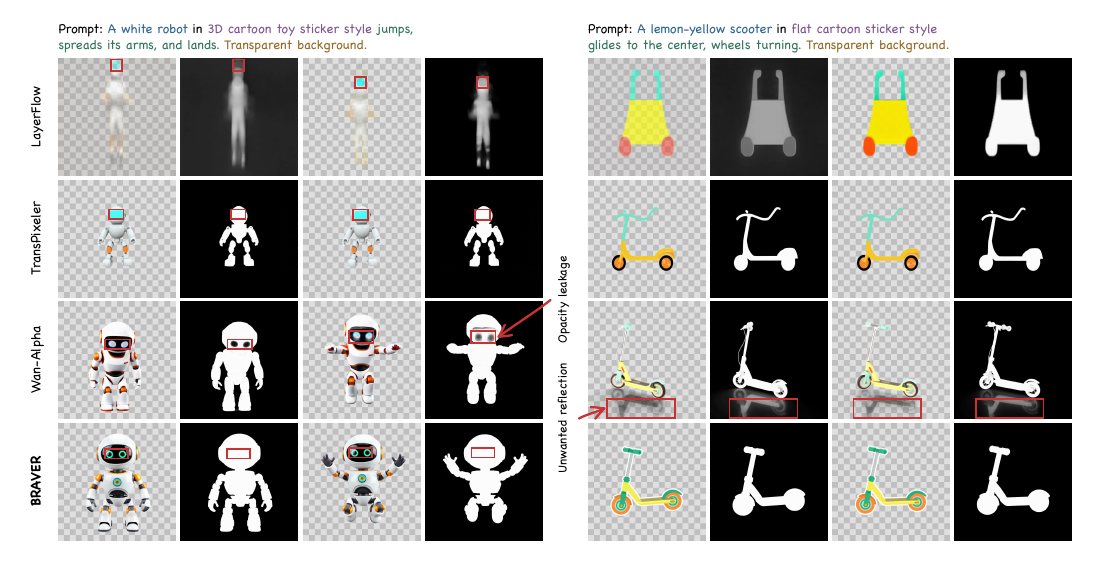}
\caption{\textbf{Qualitative T2RGBA comparison.} LayerFlow, TransPixeler,
Wan-Alpha, and \textbf{BRAVER} generate a jumping cartoon toy robot
and a gliding scooter in cartoon style from
corresponding method-adapted prompts. Red boxes mark the robot's eye regions across all methods
and unwanted floor reflections in Wan-Alpha's scooter results,
where extraneous scene content is encoded in the generated alpha.
Wan-Alpha exhibits opacity leakage in the eye regions, illustrating the local-opacity issue discussed
in Section~\ref{sec:intro}.
\secref{sec:qualitative}}
\label{fig:t2rgba}
\end{figure}

\begin{table}[tb]
\centering
\captionsetup{skip=4pt}
\caption{\textbf{Video-to-RGBA evaluation on 500 cases.}
(a) Alpha reconstruction.
(b) Compositing PSNR across four background types, background leakage,
and halo scores.
(c) Foreground fidelity and decontamination; MAE is RGB $\times10^3$.
PSNR is in dB; arrows indicate better performance.
\secref{sec:results}}
\label{tab:v2rgba}
\footnotesize
\setlength{\tabcolsep}{4pt}
\renewcommand{\arraystretch}{1.05}
\textit{(a) Alpha reconstruction}\par\smallskip
\begin{tabular*}{\linewidth}{@{\extracolsep{\fill}}>{\raggedright\arraybackslash}p{0.28\linewidth}rrrrr@{}}
\toprule
Method & MAD $\downarrow$ & MSE $\downarrow$ & GRAD $\downarrow$ & CONN $\downarrow$ & DTSSD $\downarrow$ \\
\midrule
\methodentry{MatAnyone}{MatAnyone} & 106.436 & 90.037 & 12.215 & 44.490 & 4.010 \\
\methodentry{MatAnyone 2}{yang2025matanyone2} & 97.344 & 81.635 & 9.725 & 40.605 & \textbf{3.534} \\
\methodentry{SAM2Matting}{shen2026sam2matting} & 83.738 & 65.374 & 13.896 & 34.376 & 4.996 \\
\methodentry{VideoMaMa}{lim2026videomama} & 106.723 & 86.424 & 11.667 & 44.209 & 3.843 \\
\midrule
\textbf{BRAVER} & \textbf{27.677} & \textbf{13.980} & \textbf{7.338} & \textbf{10.218} & 3.806 \\
\bottomrule
\end{tabular*}
\par\smallskip
\textit{(b) Multi-background compositing}\par\smallskip
\begin{tabular*}{\linewidth}{@{\extracolsep{\fill}}>{\raggedright\arraybackslash}p{0.28\linewidth}rrrrrr@{}}
\toprule
& \multicolumn{4}{c}{PSNR (dB)} & & \\
\cmidrule(lr){2-5}
Method & Black $\uparrow$ & White $\uparrow$ & Colored $\uparrow$ & Natural $\uparrow$ & Leakage $\downarrow$ & Halo $\downarrow$ \\
\midrule
\methodentry{MatAnyone}{MatAnyone} & 30.16 & 29.23 & 29.30 & 40.56 & 17.82 & 91.71 \\
\methodentry{MatAnyone 2}{yang2025matanyone2} & 31.73 & 30.88 & 30.97 & \textbf{43.61} & 18.31 & 80.45 \\
\methodentry{SAM2Matting}{shen2026sam2matting} & 29.40 & 29.46 & 28.85 & 34.87 & 8.30 & 85.35 \\
\methodentry{VideoMaMa}{lim2026videomama} & 28.98 & 28.55 & 28.34 & 38.94 & 16.88 & 100.74 \\
\midrule
\textbf{BRAVER} & \textbf{31.83} & \textbf{31.73} & \textbf{31.01} & 42.03 & \textbf{2.86} & \textbf{54.11} \\
\bottomrule
\end{tabular*}
\par\smallskip
\textit{(c) Foreground fidelity and decontamination}\par\smallskip
\begin{tabular*}{\linewidth}{@{\extracolsep{\fill}}>{\raggedright\arraybackslash}p{0.28\linewidth}rrrrrr@{}}
\toprule
& \multicolumn{3}{c}{Premultiplied foreground} & \multicolumn{3}{c}{Semi-transparent band MAE $\downarrow$} \\
\cmidrule(lr){2-4}\cmidrule(l){5-7}
Method & PSNR $\uparrow$ & SSIM $\uparrow$ & LPIPS $\downarrow$ & Premult. & White & Colored \\
\midrule
\methodentry{MatAnyone}{MatAnyone} & 30.83 & 0.8685 & 0.1523 & 104.43 & 118.87 & 104.28 \\
\methodentry{MatAnyone 2}{yang2025matanyone2} & \textbf{32.75} & 0.8771 & 0.1331 & 89.12 & 108.70 & 92.30 \\
\methodentry{SAM2Matting}{shen2026sam2matting} & 30.21 & 0.8682 & 0.1654 & 91.75 & 98.30 & 88.07 \\
\methodentry{VideoMaMa}{lim2026videomama} & 29.53 & 0.8511 & 0.1733 & 118.03 & 122.31 & 111.36 \\
\midrule
\textbf{BRAVER} & 31.83 & \textbf{0.9217} & \textbf{0.0694} & \textbf{55.82} & \textbf{63.84} & \textbf{57.24} \\
\bottomrule
\end{tabular*}
\end{table}

\noindent\textbf{Metrics.}
VAE reconstruction uses PSNR, SSIM~\citep{wang2004ssim}, and
LPIPS~\citep{zhang2018lpips} separately on alpha and premultiplied RGB.
Text-to-RGBA evaluation follows the five dimensions of
Wan-Alpha~\citep{wan_alpha}: text alignment, aesthetic quality, naturalness,
motion smoothness, and temporal flickering. VBench~\citep{huang2023vbench}
provides the aesthetic, smoothness, and flickering scores; Seed2.1 Pro rates
subject/style alignment and naturalness from 1 to 5 under a shared rubric.
T2RGBA and I2RGBA scores use white-background composites,
following the Wan-Alpha protocol so that scores remain comparable with that
baseline. I2RGBA additionally reports
VBench-I2V subject consistency.
Blinded human judgments assess overall visual quality and alpha cleanliness.
Reconstruction
scores apply only where spatially and temporally aligned ground truth exists,
not to unconstrained future frames. Scores are averaged over frames within
each video, and videos contribute equally to each mean.

\noindent\textbf{Alpha defect evaluation.}
A white composite can hide dirty alpha, but free generation has no unique
per-pixel ground truth, so reference-based errors such as alpha MAD are
undefined for T2RGBA and I2RGBA. We therefore score alpha directly in five
dimensions: abnormal transparency (holes in regions that should be opaque),
structural defects, background residue, edge defects (halos and aliasing
in the boundary band), and temporal flicker. A vision--language judge
(GPT-6.1-sol) receives the alpha, replicated to three channels and placed
side by side with the RGB foreground, together with the task prompt, and
scores each dimension from 1 to 5, where 5 is defect-free; a score below 3
counts as a defect. The same model, prompt, rubric, and threshold apply to
every method and task. We report the percentage of outputs with a defect
in each dimension, and an overall alpha-quality score in $[0,1]$ derived from
the same judgments.

\noindent\textbf{Video-to-RGBA metrics.}
With ground truth available, V2RGBA reports alpha MAD, MSE, gradient (GRAD),
and connectivity (CONN) errors ($\times10^3$) and the temporal error DTSSD,
using the evaluation code of MatAnyone~\citep{MatAnyone}. To measure reuse,
each output is composited over black, white, colored, and natural
backgrounds. Composite PSNR is computed on the full frame. Background leakage
is the RGB MAE ($\times10^3$) between the composite and the background inside
the ground-truth transparent region ($\alpha^\star<0.01$), and halo is the
RGB MAE against the ground-truth composite inside the boundary band
($0.01\le\alpha^\star\le0.99$, dilated by 3 pixels); both are macro-averaged
over the four backgrounds. Foreground fidelity compares the premultiplied
foreground with ground truth by PSNR, SSIM, and LPIPS, and decontamination
measures premultiplied-foreground, white-recomposite, and colored-recomposite
MAE inside the same dilated band. All regions are defined by ground-truth
alpha and shared across methods. BRAVER uses its generated foreground color.
Alpha-only baselines use the input RGB as foreground for compositing and are
decontaminated with the known source background for the foreground metrics.
\subsection{Quantitative Results}
\label{sec:results}

\noindent\textbf{VAE reconstruction evaluation.}
On approximately 3K validation videos, the complete BRAVER VAE improves
all six metrics over Wan-Alpha~\citep{wan_alpha}, gaining 0.905 dB alpha PSNR
and 1.386 dB premultiplied-RGB PSNR (Table~\ref{tab:vae}).
Removing FADE worsens all six metrics, reducing alpha and premultiplied-RGB
PSNR by 0.403 and 1.251 dB, respectively.
All variants use identical evaluation clips and preprocessing with native
encode/decode conventions; the validation clips are disjoint from training
by asset and parent identifiers.

\begin{table}[tb]
\centering
\captionsetup{skip=4pt}
\caption{\textbf{Expanded and repeated text-to-RGBA evaluation.}
(a) 300 prompts, one seed: quality scores and alpha defect rates (\%).
(b) A separate random set of 100 prompts sampled with three seeds; mean
$\pm$ standard deviation across seeds. $\alpha$-Q is the judge's overall
alpha-quality score in $[0,1]$. These prompt sets differ from that of
Table~\ref{tab:t2rgba}, so scores are not compared across tables.
\secref{sec:results}}
\label{tab:t2rgba_ext}
\scriptsize
\setlength{\tabcolsep}{2pt}
\renewcommand{\arraystretch}{1.08}
\textit{(a) 300 prompts}\par\smallskip
\begin{tabular*}{\linewidth}{@{\extracolsep{\fill}}lcccccccccc@{}}
\toprule
& \multicolumn{5}{c}{Quality $\uparrow$} & \multicolumn{5}{c}{Alpha defect rate (\%) $\downarrow$} \\
\cmidrule(lr){2-6}\cmidrule(l){7-11}
Method & Aesth. & Imaging & Align. & Natur. & $\alpha$-Q & Abn.\ transp. & Struct. & Bg.\ res. & Edge & Flicker \\
\midrule
Wan2.1-T2V + MatAnyone & 0.5497 & 0.5532 & 4.03 & 4.49 & 0.9146 & 8.7 & 12.0 & 11.3 & 20.3 & 3.3 \\
Wan-Alpha & 0.5420 & 0.5162 & 3.43 & 4.32 & 0.9787 & 4.7 & 1.0 & 5.0 & 6.3 & 2.7 \\
\textbf{BRAVER} & \textbf{0.5844} & \textbf{0.5783} & \textbf{4.26} & \textbf{4.70} & \textbf{0.9913} & \textbf{1.0} & \textbf{0.7} & \textbf{1.7} & \textbf{2.3} & \textbf{0.3} \\
\bottomrule
\end{tabular*}
\par\medskip
\textit{(b) 100 prompts $\times$ 3 seeds}\par\smallskip
\begin{tabular*}{\linewidth}{@{\extracolsep{\fill}}lccccc@{}}
\toprule
Method & Aesth. $\uparrow$ & Imaging $\uparrow$ & Align. $\uparrow$ & Natur. $\uparrow$ & $\alpha$-Q $\uparrow$ \\
\midrule
Wan2.1-T2V + MatAnyone & 0.5411 $\pm$ 0.0014 & 0.5462 $\pm$ 0.0060 & 3.92 $\pm$ 0.08 & 4.34 $\pm$ 0.01 & 0.9167 $\pm$ 0.0090 \\
Wan-Alpha & 0.5430 $\pm$ 0.0019 & 0.4968 $\pm$ 0.0023 & 3.26 $\pm$ 0.07 & 4.37 $\pm$ 0.08 & 0.9781 $\pm$ 0.0052 \\
\textbf{BRAVER} & \textbf{0.5983} $\pm$ 0.0023 & \textbf{0.5594} $\pm$ 0.0039 & \textbf{4.17} $\pm$ 0.09 & \textbf{4.67} $\pm$ 0.08 & \textbf{0.9915} $\pm$ 0.0051 \\
\bottomrule
\end{tabular*}
\end{table}

\noindent\textbf{Text-to-RGBA evaluation.}
Table~\ref{tab:t2rgba} compares Wan-Alpha~\citep{wan_alpha},
LayerFlow~\citep{ji2025layerflow}, the released CogVideoX-5B~\citep{cogvideox}
TransPixeler~\citep{wang2025transpixeler}, and
Wan2.1-T2V~\citep{wan2025wan} + MatAnyone~\citep{MatAnyone} with automatic
mask initialization. Under method-specific settings,
BRAVER leads on the 100 prompts in alignment,
aesthetics, naturalness, and anti-flickering. These scores measure composites,
not alpha quality; alpha is evaluated directly in Tables~\ref{tab:t2rgba_ext} and~\ref{tab:defects}.
On the expanded 300-prompt set (Table~\ref{tab:t2rgba_ext}a), BRAVER
leads Wan-Alpha and Wan2.1-T2V + MatAnyone on all five quality scores and
has the lowest rate in every alpha defect dimension. The largest gaps over
Wan2.1-T2V + MatAnyone are in edge defects (2.3\% versus 20.3\%) and
structural defects (0.7\% versus 12.0\%). Across three seeds on a separate
set of 100 prompts (Table~\ref{tab:t2rgba_ext}b), BRAVER again leads every
score and seed variation is small.

\begin{figure}[tb]
\centering
\captionsetup{skip=4pt}
\includegraphics[width=\linewidth,trim=0bp 5bp 0bp 2bp,clip]{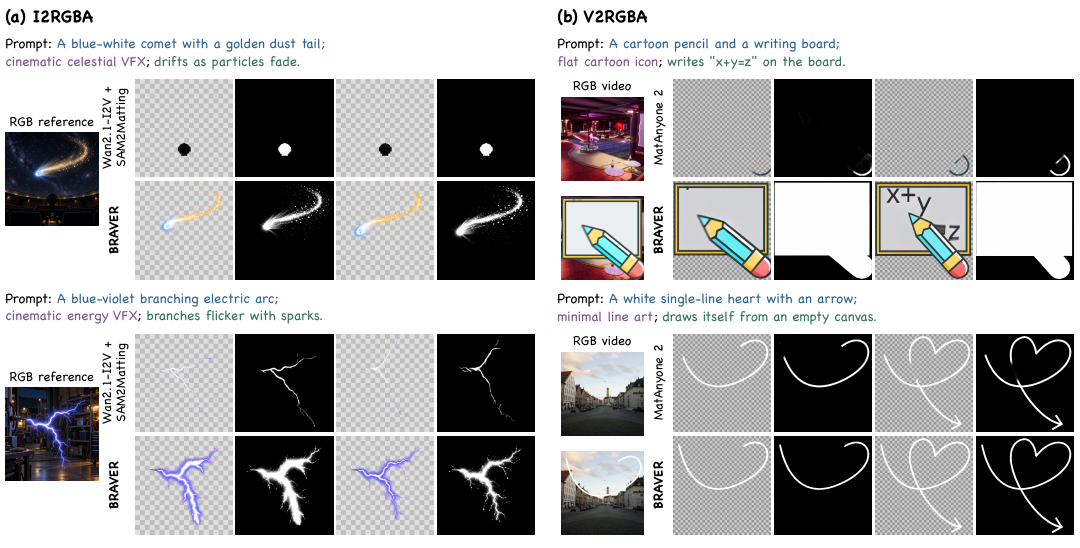}
\caption{\textbf{Qualitative I2RGBA and V2RGBA comparisons.}
(a) RGB-reference animation with Wan2.1-I2V + SAM2Matting and
\textbf{BRAVER}.
(b) Video-conditioned extraction of a pencil sticker and a drawn heart arrow.
The shown MatAnyone 2 results omit much of the pencil asset and segments
of the arrow. Matting baselines are initialized with a ground-truth
first-frame mask.
\secref{sec:qualitative}}
\label{fig:qualitative}
\end{figure}

\noindent\textbf{Matte-free image-to-RGBA.}
On 100 shared RGB references and motion prompts, BRAVER outperforms
Wan2.1-I2V~\citep{wan2025wan} followed by
SAM2Matting~\citep{shen2026sam2matting}, \mbox{MatAnyone}~\citep{MatAnyone}, or
MatAnyone~2~\citep{yang2025matanyone2} across all three metrics
(Table~\ref{tab:i2rgba}). Baselines use automatic BiRefNet first-frame
masks and generated RGB as foreground color. The Ref.\ score includes
the reference background. Wan2.1-I2V-14B-480P samples with 40-step UniPC,
CFG 5, and shift 3; BRAVER uses four-step sampling.

\begin{table}[tb]
\captionsetup{skip=4pt,justification=raggedright,singlelinecheck=false}
\begin{minipage}[b]{0.485\linewidth}
\caption{\textbf{Alpha defect rates (\%).} Share of outputs scored below 3
(of 5) by the judge of Section~\ref{sec:setup} for abnormal transparency
(Abn.), structural defects (Struct.), background residue (Bg.), edge
defects, and temporal flicker. Best in bold.
\secref{sec:results}}
\label{tab:defects}
\end{minipage}\hfill
\begin{minipage}[b]{0.485\linewidth}
\caption{\textbf{Joint versus single-task training.} Single-task models train
on one task only, under the same data and optimization budget as BRAVER.
Alpha errors are $\times10^3$; Subj./Ref.: subject consistency across frames
and with the reference. Best in bold.
\secref{sec:results}}
\label{tab:joint}
\end{minipage}
\par\nointerlineskip
\scriptsize
\setlength{\tabcolsep}{1.5pt}
\begin{minipage}[t]{0.485\linewidth}
\renewcommand{\arraystretch}{1.05}
\begin{tabular*}{\linewidth}[t]{@{\extracolsep{\fill}}lccccc@{}}
\toprule
Method & Abn.\,$\downarrow$ & Struct.\,$\downarrow$ & Bg.\,$\downarrow$ & Edge\,$\downarrow$ & Flicker\,$\downarrow$ \\
\midrule
\multicolumn{6}{@{}l}{\textit{(a) T2RGBA, 100 prompts}} \\
Wan2.1 + MatAnyone & 8 & 18 & 12 & 20 & 1 \\
Wan-Alpha & 11 & \textbf{1} & \textbf{1} & 2 & 1 \\
LayerFlow & 76 & 31 & 100 & 10 & 22 \\
TransPixeler & \textbf{3} & 5 & 7 & 33 & 1 \\
\textbf{BRAVER} & \textbf{3} & \textbf{1} & \textbf{1} & \textbf{1} & \textbf{0} \\
\midrule
\multicolumn{6}{@{}l}{\textit{(b) I2RGBA, 100 references}} \\
Wan2.1 + SAM2Matting & 24 & 18 & 4 & 4 & 14 \\
Wan2.1 + MatAnyone & 18 & 33 & 8 & 4 & \textbf{1} \\
Wan2.1 + MatAnyone 2 & 20 & 12 & 14 & 3 & 2 \\
\textbf{BRAVER} & \textbf{5} & \textbf{3} & \textbf{3} & \textbf{1} & 2 \\
\midrule
\multicolumn{6}{@{}l}{\textit{(c) V2RGBA, 500 clips}} \\
MatAnyone & 19.8 & 19.2 & 16.4 & 15.2 & 4.0 \\
MatAnyone 2 & 17.2 & 20.0 & 20.4 & 11.0 & 7.2 \\
SAM2Matting & 5.4 & 13.2 & 6.8 & 6.4 & 3.8 \\
VideoMaMa & 2.0 & 7.8 & 9.0 & 2.8 & 2.6 \\
\textbf{BRAVER} & \textbf{1.0} & \textbf{5.2} & \textbf{6.2} & \textbf{1.4} & \textbf{2.2} \\
\bottomrule
\end{tabular*}
\end{minipage}\hfill
\begin{minipage}[t]{0.485\linewidth}
\renewcommand{\arraystretch}{1.96}
\begin{tabular*}{\linewidth}[t]{@{\extracolsep{\fill}}lccccc@{}}
\toprule
\textit{(a) T2RGBA} & Align.\,$\uparrow$ & Aesth.\,$\uparrow$ & Natur.\,$\uparrow$ & Smooth.\,$\uparrow$ & Flicker\,$\uparrow$ \\
\midrule
T2RGBA only & 4.04 & 0.5697 & 4.72 & \textbf{0.9932} & \textbf{0.9920} \\
\textbf{BRAVER} & \textbf{4.25} & \textbf{0.5969} & \textbf{4.87} & 0.9928 & 0.9919 \\
\midrule
\textit{(b) I2RGBA} & Aesth.\,$\uparrow$ & Imaging\,$\uparrow$ & Subj.\,$\uparrow$ & Ref.\,$\uparrow$ & \\
\midrule
I2RGBA only & 0.6176 & 0.5739 & 0.9665 & 0.8525 & \\
\textbf{BRAVER} & \textbf{0.6266} & \textbf{0.5784} & \textbf{0.9811} & \textbf{0.8560} & \\
\midrule
\textit{(c) V2RGBA} & MAD\,$\downarrow$ & MSE\,$\downarrow$ & GRAD\,$\downarrow$ & CONN\,$\downarrow$ & DTSSD\,$\downarrow$ \\
\midrule
V2RGBA only & 36.859 & 21.703 & 11.363 & 14.007 & 5.043 \\
\textbf{BRAVER} & \textbf{27.677} & \textbf{13.980} & \textbf{7.338} & \textbf{10.218} & \textbf{3.806} \\
\bottomrule
\end{tabular*}
\end{minipage}
\end{table}

\noindent\textbf{Video-to-RGBA evaluation.}
The 500 cases consist of 250 sticker and 250 effect clips.
BRAVER achieves the lowest alpha MAD, MSE, GRAD, and CONN
(Table~\ref{tab:v2rgba}). It also achieves the highest compositing
PSNR on black, white, and colored backgrounds and the lowest background
leakage and halo scores. MatAnyone 2 leads on natural-background PSNR
and DTSSD.
BRAVER needs no first-frame mask, whereas the matting baselines receive one
derived from ground truth. Its DTSSD (3.806) is second to MatAnyone 2 (3.534);
on the 250 effect clips it is 4.175, versus 4.098 for VideoMaMa.
With its native foreground color, BRAVER obtains the second-highest
premultiplied-foreground PSNR, the highest SSIM, the lowest LPIPS (0.0694), and the
lowest decontamination errors (Table~\ref{tab:v2rgba}c), even
though the baselines are decontaminated with the known source background.
Its white- and colored-recomposite errors exceed its premultiplied-foreground
error by only 14.4\% and 2.5\%.

\noindent\textbf{Alpha defect evaluation.}
Table~\ref{tab:defects} applies the defect evaluation of
Section~\ref{sec:setup} to the 100 T2RGBA prompts, the 100
I2RGBA references, and the 500 V2RGBA clips. On T2RGBA, BRAVER has the
lowest or tied-lowest rate in all five dimensions; LayerFlow's alpha shows
background residue on every prompt. On I2RGBA, BRAVER is lowest in four of
five dimensions, the exception being temporal flicker (2\% versus 1\% for
Wan2.1-I2V + MatAnyone). The largest gaps are in abnormal transparency
(5\% versus 20--24\% for the MatAnyone~2 and SAM2Matting pipelines) and
structural defects (3\% versus 18\% and 33\% for the SAM2Matting and
MatAnyone pipelines). On
V2RGBA, BRAVER is lowest in all five dimensions; edge defects fall to 1.4\%
from 6.4--15.2\% for MatAnyone, MatAnyone~2, and SAM2Matting. The margins
over SAM2Matting in background residue (6.2\% versus 6.8\%) and over
VideoMaMa in edge defects (1.4\% versus 2.8\%) are small.

\begin{table}[t]
\centering
\captionsetup{skip=4pt}
\caption{\textbf{Teacher regularization and T2RGBA pre-adaptation.}
\emph{w/o teacher} shares BRAVER's pre-adapted base; \emph{w/o pre-adaptation}
also disables the teacher. (a) Generation quality; Ref.\ as in
Table~\ref{tab:joint}. (b) V2RGBA alpha errors ($\times10^3$); the
BRAVER row is that of Table~\ref{tab:v2rgba}.
\secref{sec:results}}
\label{tab:teacher}
\scriptsize
\setlength{\tabcolsep}{2pt}
\renewcommand{\arraystretch}{1.08}
\textit{(a) Generation quality}\par\smallskip
\begin{tabular*}{\linewidth}{@{\extracolsep{\fill}}lccccccccc@{}}
\toprule
& & & \multicolumn{4}{c}{T2RGBA $\uparrow$} & \multicolumn{3}{c}{I2RGBA $\uparrow$} \\
\cmidrule(lr){4-7}\cmidrule(l){8-10}
Variant & Teacher & Pre-adapt. & Aesth. & Imaging & Align. & Natur. & Ref. & Aesth. & Imaging \\
\midrule
w/o teacher & -- & \checkmark & 0.5864 & 0.5377 & 4.20 & 4.66 & 0.8525 & 0.6145 & 0.5647 \\
w/o pre-adaptation & -- & -- & 0.5898 & 0.5702 & 4.14 & 4.78 & 0.8555 & 0.6215 & 0.5684 \\
\textbf{BRAVER} & \checkmark & \checkmark & \textbf{0.5969} & \textbf{0.5917} & \textbf{4.25} & \textbf{4.87} & \textbf{0.8560} & \textbf{0.6266} & \textbf{0.5784} \\
\bottomrule
\end{tabular*}
\par\medskip
\textit{(b) V2RGBA alpha errors}\par\smallskip
\begin{tabular*}{\linewidth}{@{\extracolsep{\fill}}lccccc@{}}
\toprule
Variant & MAD $\downarrow$ & MSE $\downarrow$ & GRAD $\downarrow$ & CONN $\downarrow$ & DTSSD $\downarrow$ \\
\midrule
w/o teacher & 27.831 & 14.395 & 7.693 & 10.428 & 3.939 \\
w/o pre-adaptation & 29.406 & 20.854 & 14.152 & 13.447 & 6.512 \\
\textbf{BRAVER} & \textbf{27.677} & \textbf{13.980} & \textbf{7.338} & \textbf{10.218} & \textbf{3.806} \\
\bottomrule
\end{tabular*}
\end{table}

\par\bigskip\noindent\begin{minipage}{\textwidth}
\noindent
\begin{minipage}[t]{0.43\textwidth}
\vspace{0pt}
\raggedright
\noindent\textbf{Design ablation.}
Removing task modulation disables both Input FiLM and task-dependent AdaLN
(Table~\ref{tab:ablation}). Solid-background-only training yields poor
foreground separation on varied backgrounds, with V2RGBA alpha MAD of 322.251
versus 31.531 for BRAVER on the original 100-clip V2RGBA set.

\noindent\textbf{Human preference.}
We recruited 43 participants to compare anonymized, left/right-randomized
video pairs for overall visual quality and alpha cleanliness.
Figure~\ref{fig:preference} summarizes 215 comparisons per baseline
across five baselines: Wan-Alpha, LayerFlow, TransPixeler,
Wan2.1 + MatAnyone, and Wan2.1 + SAM2Matting.
\end{minipage}\hfill
\begin{minipage}[t]{0.54\textwidth}
\vspace{0pt}
\centering
\definecolor{prefOurs}{HTML}{9BDCB5}
\definecolor{prefBase}{HTML}{CED7E1}
\definecolor{prefTie}{HTML}{F1F2F4}
\resizebox{\linewidth}{!}{%
\begin{tikzpicture}[x=1cm,y=1.39cm,font=\rmfamily\fontsize{7}{8}\selectfont,text=black,inner sep=1pt]
\path[use as bounding box] (0,-0.31) rectangle (7.45,3.13);
\node at (1.2417,2.98) {\raisebox{-0.1ex}{\textcolor{prefBase}{\rule{1.7mm}{1.7mm}}}\hspace{3pt}Baseline better};
\node at (3.725,2.98) {\raisebox{-0.1ex}{\textcolor{prefTie}{\rule{1.7mm}{1.7mm}}}\hspace{3pt}Same};
\node at (6.2083,2.98) {\raisebox{-0.1ex}{\textcolor{prefOurs}{\rule{1.7mm}{1.7mm}}}\hspace{3pt}\textbf{Ours better}};
\node[align=center] at (4.43,2.58) {Overall visual\\quality};
\node[align=center] at (6.47,2.58) {Alpha\\cleanliness};
\node[anchor=west,font=\rmfamily\fontsize{7}{8}\selectfont\bfseries] at (0.08,2.16) {Text-conditioned: direct RGBA generation};
\node[anchor=west,font=\rmfamily\fontsize{7}{8}\selectfont\bfseries] at (0.08,0.85) {Text-conditioned: RGB generation + matting};
\node[anchor=west,font=\rmfamily\fontsize{7}{8}\selectfont\bfseries] at (0.08,0.17) {Image-conditioned: RGB generation + matting};
\foreach \label/\y in {Wan-Alpha/1.85,LayerFlow/1.53,TransPixeler/1.21,Wan2.1 + MatAnyone/0.53,Wan2.1 + SAM2Matting/-0.15} {
  \node[anchor=west] at (0.16,\y) {\label};
}
\foreach \x/\y/\b/\t/\o in {%
    4.43/1.85/40/29/146,6.47/1.85/37/23/155,%
    4.43/1.53/14/14/187,6.47/1.53/3/15/197,%
    4.43/1.21/3/13/199,6.47/1.21/3/6/206,%
    4.43/0.53/26/52/137,6.47/0.53/23/39/153,%
    4.43/-0.15/17/30/168,6.47/-0.15/11/15/189} {
  \pgfmathsetmacro{\total}{\b+\t+\o}
  \pgfmathsetmacro{\lo}{\x-0.90}
  \pgfmathsetmacro{\splitA}{\lo+1.8*\b/\total}
  \pgfmathsetmacro{\splitB}{\splitA+1.8*\t/\total}
  \pgfmathsetmacro{\pct}{\o/\total*100}
  \fill[prefBase] (\lo,\y-0.135) rectangle (\splitA,\y+0.135);
  \fill[prefTie] (\splitA,\y-0.135) rectangle (\splitB,\y+0.135);
  \fill[prefOurs] (\splitB,\y-0.135) rectangle (\x+0.90,\y+0.135);
  \node[font=\rmfamily\fontsize{6}{7}\selectfont] at ({\splitB+0.9*\o/\total},\y)
    {\pgfmathprintnumber[fixed,precision=1,fixed zerofill]{\pct}\%};
}
\end{tikzpicture}}
\captionsetup{skip=4pt,hypcap=false}
\captionof{figure}{\textbf{GSB user preference.}
Good/same/bad judgments from 43 participants; 215 comparisons per baseline.
Labels show the percentage preferring ours.
\secref{sec:results}}
\label{fig:preference}

\end{minipage}
\end{minipage}\par\bigskip

\noindent\textbf{Joint versus single-task training.}
We train T2RGBA-only, I2RGBA-only, and V2RGBA-only counterparts under the
same budget (Table~\ref{tab:joint}). Joint training improves text
alignment, aesthetic quality, and naturalness on T2RGBA
(4.25/0.5969/4.87 versus 4.04/0.5697/4.72), with smoothness and flicker
within 0.0004 of the single-task model, and improves all four I2RGBA scores.
For V2RGBA, starting from the jointly trained model lowers all five alpha
errors relative to V2RGBA-only training, reducing MAD from 36.859 to 27.677;
the gain holds on both stickers (10.685 to 5.667) and effects (63.033 to
49.687).

\noindent\textbf{Teacher regularization and pre-adaptation.}
The w/o-teacher variant shares BRAVER's T2RGBA pre-adapted base, isolating
teacher regularization; the w/o-pre-adaptation variant also disables the
teacher, so comparing it with w/o teacher isolates pre-adaptation
(Table~\ref{tab:teacher}). Teacher regularization improves all seven
quality scores, for example T2RGBA imaging quality from 0.5377 to 0.5917,
and all five alpha errors. With the teacher disabled in both variants,
pre-adaptation raises text alignment (4.20 versus 4.14) and improves alpha
(MAD 27.831 versus 29.406), while the other quality scores decrease; T2RGBA
imaging quality drops from 0.5702 to 0.5377. Teacher regularization thus
mainly preserves generation quality, and pre-adaptation mainly benefits
text alignment and alpha; the full model is best on every metric.

\subsection{Qualitative Results}
\label{sec:qualitative}

\begin{figure}[tb]
\centering
\includegraphics[width=\linewidth]{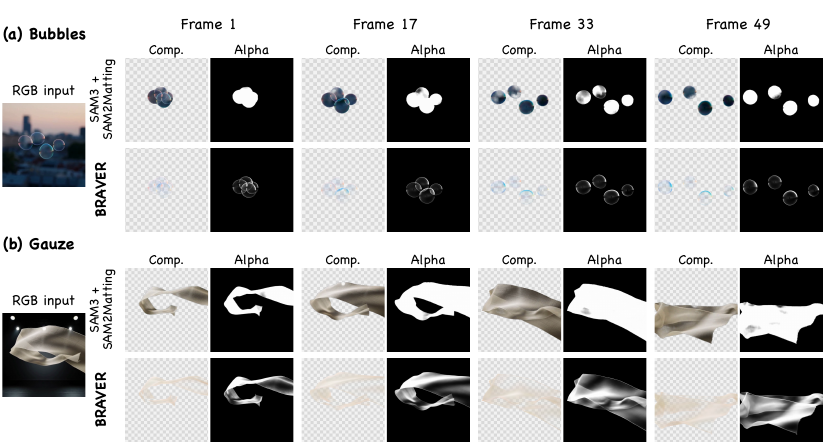}
\captionsetup{skip=4pt}
\caption{\textbf{V2RGBA on translucent bubbles and gauze.}
Each case shows a representative RGB input at left and four output frames,
with checkerboard composites and alpha side by side.
Compared with SAM3 + SAM2Matting, BRAVER retains more graded transparency
within the bubbles and gauze folds.
\secref{sec:qualitative}}
\label{fig:translucent}
\end{figure}

\noindent\textbf{Qualitative comparisons.}
Figures~\ref{fig:t2rgba} and~\ref{fig:qualitative} compare
checkerboard composites and alpha across sampled frames for text-, image-, and
video-conditioned generation.

\noindent\textbf{Generation from T2I references.}
The 100 generated RGB references in Table~\ref{tab:i2rgba} cover
characters, products, decorative elements, fine structures, and translucent
effects. Animating these GPT-image-2.5~\citep{openai2026gptimage25} outputs with
BRAVER evaluates the text-to-image-to-RGBA workflow without input mattes.

\noindent\textbf{Video-to-RGBA comparison.}
We compare BRAVER with MatAnyone 2~\citep{yang2025matanyone2},
MatAnyone~\citep{MatAnyone}, SAM2Matting~\citep{shen2026sam2matting}, and
VideoMaMa~\citep{lim2026videomama}.
All methods receive the same composited RGB videos; BRAVER additionally
uses text, while the matting baselines use a first-frame binary mask
defined by ground-truth alpha greater than $1/255$.
Figure~\ref{fig:qualitative}(b) shows a pencil sticker and a progressively
drawn heart arrow, comparing the recovered foreground structure across frames.
Figure~\ref{fig:translucent} further compares bubbles
and gauze with SAM3 + SAM2Matting. BRAVER preserves graded alpha within
these translucent structures, while the baseline produces largely opaque regions.

\section{Conclusion}

We presented BRAVER, a unified framework that creates reusable RGBA
animations from text, RGB images, or RGB videos without input mattes or a
separate matting stage. Region-aware alpha supervision, shared adaptation of a
pretrained video prior, and background-diverse reference training let a single
model handle all three tasks, and joint training benefits each of them. On
text prompts, BRAVER produces edge defects in 2.3\% of outputs versus 20.3\%
for RGB generation followed by matting; on video inputs, it reduces alpha MAD
by 66.9\% relative to the best baseline. Cluttered references, severe
occlusion, and refraction still cause alpha errors. Our quantitative V2RGBA
evaluation relies on synthetic composites, and the defect rates on a single
automated judge. Future work includes finer foreground control, longer
animations, and multiple interacting layers.

\FloatBarrier

\bibliographystyle{preprint}
\bibliography{references}

\begin{thebibliography}{91}
\providecommand{\natexlab}[1]{#1}
\providecommand{\url}[1]{\texttt{#1}}
\expandafter\ifx\csname urlstyle\endcsname\relax
  \providecommand{\doi}[1]{doi: #1}\else
  \providecommand{\doi}{doi: \begingroup \urlstyle{rm}\Url}\fi

\bibitem[Bai et~al.(2025)Bai, Zhou, Wang, Chen, Yang, Lei, and
  Wang]{layeranimate}
Jingqi Bai, Jingkai Zhou, Benzhi Wang, Weihua Chen, Yang Yang, Zhen Lei, and
  Fan Wang.
\newblock {Layer-Animate} for transparent video generation.
\newblock In \emph{IEEE International Conference on Acoustics, Speech and
  Signal Processing (ICASSP)}, pp.\  1--5, 2025.
\newblock \doi{10.1109/ICASSP49660.2025.10887999}.

\bibitem[Blattmann et~al.(2023)Blattmann, Dockhorn, Kulal, Mendelevitch,
  Kilian, Lorenz, Levi, English, Voleti, Letts, Jampani, and
  Rombach]{blattmann2023stablevideo}
Andreas Blattmann, Tim Dockhorn, Sumith Kulal, Daniel Mendelevitch, Maciej
  Kilian, Dominik Lorenz, Yam Levi, Zion English, Vikram Voleti, Adam Letts,
  Varun Jampani, and Robin Rombach.
\newblock Stable video diffusion: Scaling latent video diffusion models to
  large datasets.
\newblock \emph{arXiv preprint arXiv:2311.15127}, 2023.
\newblock \doi{10.48550/arXiv.2311.15127}.

\bibitem[Chang et~al.(2025)Chang, Wang, Tang, Wang, and
  Yang]{chang2025sparsedit}
Shuning Chang, Pichao Wang, Jiasheng Tang, Fan Wang, and Yi~Yang.
\newblock {SparseDiT}: Token sparsification for efficient diffusion
  transformer.
\newblock In \emph{Advances in Neural Information Processing Systems
  (NeurIPS)}, volume~38, 2025.
\newblock \doi{10.52202/085713-3060}.

\bibitem[Chen et~al.(2025)Chen, Jiang, Wang, Wu, Li, Zhang, Yanai, Chen, and
  Yuan]{chen2025prismlayers}
Junwen Chen, Heyang Jiang, Yanbin Wang, Keming Wu, Ji~Li, Chao Zhang, Keiji
  Yanai, Dong Chen, and Yuhui Yuan.
\newblock {PrismLayers}: Open data for high-quality multi-layer transparent
  image generative models.
\newblock \emph{arXiv preprint arXiv:2505.22523}, 2025.

\bibitem[Chen et~al.(2026)Chen, Chen, and Song]{chen2025transanimate}
Xuewei Chen, Zhimin Chen, and Yiren Song.
\newblock {TransAnimate}: Taming layer diffusion to generate {RGBA} video.
\newblock In \emph{IEEE/CVF Conference on Computer Vision and Pattern
  Recognition (CVPR) Workshops}, pp.\  6083--6092, 2026.

\bibitem[Chuang et~al.(2001)Chuang, Curless, Salesin, and
  Szeliski]{chuang2001bayesian}
Yung-Yu Chuang, Brian Curless, David~H. Salesin, and Richard Szeliski.
\newblock A {Bayesian} approach to digital matting.
\newblock In \emph{IEEE Conference on Computer Vision and Pattern Recognition
  (CVPR)}, volume~2, pp.\  II--264--II--271, 2001.
\newblock \doi{10.1109/CVPR.2001.990970}.

\bibitem[Deng et~al.(2026)Deng, Yin, Guo, Wang, Fang, Yuan, Yang, Wang, Liu,
  Huang, and Ma]{deng2025magref}
Yufan Deng, Yuanyang Yin, Xun Guo, Yizhi Wang, Zhiyuan Fang, Shenghai Yuan,
  Yiding Yang, Angtian Wang, Bo~Liu, Haibin Huang, and Chongyang Ma.
\newblock {MAGREF}: Masked guidance for any-reference video generation with
  subject disentanglement.
\newblock In \emph{International Conference on Learning Representations
  (ICLR)}, pp.\  1--32, 2026.

\bibitem[Dong et~al.(2026{\natexlab{a}})Dong, Wang, Li, Lyu, and
  Lin]{wan_alpha}
Haotian Dong, Wenjing Wang, Chen Li, Jing Lyu, and Di~Lin.
\newblock Video generation with stable transparency via shiftable {RGB-A}
  distribution learner.
\newblock In \emph{IEEE/CVF Conference on Computer Vision and Pattern
  Recognition (CVPR)}, pp.\  1885--1894, 2026{\natexlab{a}}.

\bibitem[Dong et~al.(2026{\natexlab{b}})Dong, Wang, Wang, Li, Lyu, Luximon, Li,
  Su, Xu, and Lin]{dong2026wanalphapp}
Haotian Dong, Xin Wang, Wenjing Wang, Chen Li, Jing Lyu, Yan~Tina Luximon, Ping
  Li, Wanchao Su, Ke~Xu, and Di~Lin.
\newblock {Wan-Alpha++}: Animating a single {RGBA} asset into controllable
  transparent video effects.
\newblock \emph{arXiv preprint arXiv:2610.26189}, 2026{\natexlab{b}}.

\bibitem[Dwibedi et~al.(2017)Dwibedi, Misra, and Hebert]{dwibedi2017cut}
Debidatta Dwibedi, Ishan Misra, and Martial Hebert.
\newblock Cut, paste and learn: Surprisingly easy synthesis for instance
  detection.
\newblock In \emph{IEEE International Conference on Computer Vision (ICCV)},
  2017.
\newblock \doi{10.1109/ICCV.2017.146}.

\bibitem[Esser et~al.(2024)Esser, Kulal, Blattmann, Entezari, M{\"u}ller,
  Saini, Levi, Lorenz, Sauer, Boesel, Podell, Dockhorn, English, and
  Rombach]{esser2024scaling}
Patrick Esser, Sumith Kulal, Andreas Blattmann, Rahim Entezari, Jonas
  M{\"u}ller, Harry Saini, Yam Levi, Dominik Lorenz, Axel Sauer, Frederic
  Boesel, Dustin Podell, Tim Dockhorn, Zion English, and Robin Rombach.
\newblock Scaling rectified flow transformers for high-resolution image
  synthesis.
\newblock In \emph{International Conference on Machine Learning (ICML)}, volume
  235 of \emph{Proceedings of Machine Learning Research}, pp.\  12606--12633.
  PMLR, 2024.

\bibitem[Fei et~al.(2025)Fei, Li, Qiu, Wang, Dou, Wang, Xu, Fan, Chen, Li, and
  Zhou]{fei2025skyreelsa2}
Zhengcong Fei, Debang Li, Di~Qiu, Jiahua Wang, Yikun Dou, Rui Wang, Jingtao Xu,
  Mingyuan Fan, Guibin Chen, Yang Li, and Yahui Zhou.
\newblock {SkyReels-A2}: Compose anything in video diffusion transformers.
\newblock \emph{arXiv preprint arXiv:2504.02436}, 2025.

\bibitem[Ge et~al.(2025)Ge, Xie, Xu, Ke, Liu, Huang, Xue, Chen, and
  Shen]{ge2025generativevideomatting}
Yongtao Ge, Kangyang Xie, Guangkai Xu, Li~Ke, Mingyu Liu, Longtao Huang, Hui
  Xue, Hao Chen, and Chunhua Shen.
\newblock Generative video matting.
\newblock In \emph{ACM SIGGRAPH Conference Papers}, pp.\  1--10, 2025.
\newblock \doi{10.1145/3721238.3730642}.

\bibitem[Ghiasi et~al.(2021)Ghiasi, Cui, Srinivas, Qian, Lin, Cubuk, Le, and
  Zoph]{ghiasi2021copypaste}
Golnaz Ghiasi, Yin Cui, Aravind Srinivas, Rui Qian, Tsung-Yi Lin, Ekin~D.
  Cubuk, Quoc~V. Le, and Barret Zoph.
\newblock Simple copy-paste is a strong data augmentation method for instance
  segmentation.
\newblock In \emph{IEEE/CVF Conference on Computer Vision and Pattern
  Recognition (CVPR)}, 2021.
\newblock \doi{10.1109/CVPR46437.2021.00294}.

\bibitem[Guo et~al.(2024)Guo, Yang, Rao, Liang, Wang, Qiao, Agrawala, Lin, and
  Dai]{AnimateDiff}
Yuwei Guo, Ceyuan Yang, Anyi Rao, Zhengyang Liang, Yaohui Wang, Yu~Qiao,
  Maneesh Agrawala, Dahua Lin, and Bo~Dai.
\newblock {AnimateDiff}: Animate your personalized text-to-image diffusion
  models without specific tuning.
\newblock In \emph{International Conference on Learning Representations
  (ICLR)}, 2024.

\bibitem[Han et~al.(2026)Han, Shin, and Cho]{han2026trilayer}
Kyujin Han, Seungjoo Shin, and Sunghyun Cho.
\newblock Explicit layer modeling for video object insertion and layer
  decomposition.
\newblock \emph{arXiv preprint arXiv:2607.25802}, 2026.

\bibitem[Hu et~al.(2022)Hu, Shen, Wallis, Allen-Zhu, Li, Wang, Wang, and
  Chen]{hu2022lora}
Edward~J. Hu, Yelong Shen, Phillip Wallis, Zeyuan Allen-Zhu, Yuanzhi Li, Shean
  Wang, Lu~Wang, and Weizhu Chen.
\newblock {LoRA}: Low-rank adaptation of large language models.
\newblock In \emph{International Conference on Learning Representations
  (ICLR)}, 2022.

\bibitem[Hu et~al.(2025)Hu, Yu, Zhou, Liang, Zhou, Lin, and
  Lu]{hu2025hunyuancustom}
Teng Hu, Zhentao Yu, Zhengguang Zhou, Sen Liang, Yuan Zhou, Qin Lin, and
  Qinglin Lu.
\newblock {HunyuanCustom}: A multimodal-driven architecture for customized
  video generation.
\newblock \emph{arXiv preprint arXiv:2505.04512}, 2025.

\bibitem[Hu et~al.(2026)Hu, Chen, and Cun]{hu2025easyomnimatte}
Yihan Hu, Xuelin Chen, and Xiaodong Cun.
\newblock {EasyOmnimatte}: Taming pretrained inpainting diffusion models for
  end-to-end video layered decomposition.
\newblock In \emph{IEEE/CVF Conference on Computer Vision and Pattern
  Recognition (CVPR)}, pp.\  43341--43351, 2026.

\bibitem[Huang et~al.(2026)Huang, Li, Zhao, Pan, Zeng, and
  Dai]{huang2025psdiffusion}
Dingbang Huang, Wenbo Li, Yifei Zhao, Xinyu Pan, Yanhong Zeng, and Bo~Dai.
\newblock {PSDiffusion}: Harmonized multi-layer image generation via layout and
  appearance alignment.
\newblock In \emph{IEEE/CVF Winter Conference on Applications of Computer
  Vision (WACV)}, pp.\  3233--3242, 2026.
\newblock \doi{10.1109/WACV61042.2026.00316}.

\bibitem[Huang et~al.(2025)Huang, Yan, Cai, Liu, Wang, Wang, Wu, and
  Li]{DreamLayer}
Junjia Huang, Pengxiang Yan, Jinhang Cai, Jiyang Liu, Zhao Wang, Yitong Wang,
  Xinglong Wu, and Guanbin Li.
\newblock {DreamLayer}: Simultaneous multi-layer generation via diffusion
  model.
\newblock In \emph{IEEE/CVF International Conference on Computer Vision
  (ICCV)}, pp.\  3357--3366, 2025.
\newblock \doi{10.1109/ICCV51701.2025.00321}.

\bibitem[Huang et~al.(2024{\natexlab{a}})Huang, Cai, Han, Liang, Pei, Lu, Xu,
  Zhang, and Xu]{huang2024layerdiff}
Runhui Huang, Kaixin Cai, Jianhua Han, Xiaodan Liang, Renjing Pei, Guansong Lu,
  Songcen Xu, Wei Zhang, and Hang Xu.
\newblock {LayerDiff}: Exploring text-guided multi-layered composable image
  synthesis via layer-collaborative diffusion model.
\newblock In \emph{European Conference on Computer Vision (ECCV)}, volume 15134
  of \emph{Lecture Notes in Computer Science}, pp.\  144--160,
  2024{\natexlab{a}}.
\newblock \doi{10.1007/978-3-031-73116-7_9}.

\bibitem[Huang et~al.(2024{\natexlab{b}})Huang, He, Yu, Zhang, Si, Jiang,
  Zhang, Wu, Jin, Chanpaisit, Wang, Chen, Wang, Lin, Qiao, and
  Liu]{huang2023vbench}
Ziqi Huang, Yinan He, Jiashuo Yu, Fan Zhang, Chenyang Si, Yuming Jiang, Yuanhan
  Zhang, Tianxing Wu, Qingyang Jin, Nattapol Chanpaisit, Yaohui Wang, Xinyuan
  Chen, Limin Wang, Dahua Lin, Yu~Qiao, and Ziwei Liu.
\newblock {VBench}: Comprehensive benchmark suite for video generative models.
\newblock In \emph{IEEE/CVF Conference on Computer Vision and Pattern
  Recognition (CVPR)}, pp.\  21807--21818, 2024{\natexlab{b}}.
\newblock \doi{10.1109/CVPR52733.2024.02060}.

\bibitem[Ji et~al.(2025)Ji, Luo, Chen, Tu, Wang, and Zhao]{ji2025layerflow}
Sihui Ji, Hao Luo, Xi~Chen, Yuanpeng Tu, Yiyang Wang, and Hengshuang Zhao.
\newblock {LayerFlow}: A unified model for layer-aware video generation.
\newblock In \emph{ACM SIGGRAPH Conference Papers}, pp.\  1--10, 2025.
\newblock \doi{10.1145/3721238.3730662}.

\bibitem[Jiang et~al.(2025)Jiang, Han, Mao, Zhang, Pan, and Liu]{jiang2025vace}
Zeyinzi Jiang, Zhen Han, Chaojie Mao, Jingfeng Zhang, Yulin Pan, and Yu~Liu.
\newblock {VACE}: All-in-one video creation and editing.
\newblock In \emph{IEEE/CVF International Conference on Computer Vision
  (ICCV)}, pp.\  17191--17202, 2025.
\newblock \doi{10.1109/ICCV51701.2025.01597}.

\bibitem[Kang et~al.(2025)Kang, Sim, Kim, Kim, Nam, and
  Cho]{kang2025layeringdiff}
Kyoungkook Kang, Gyujin Sim, Geonung Kim, Donguk Kim, Seungho Nam, and Sunghyun
  Cho.
\newblock {LayeringDiff}: Layered image synthesis via generation, then
  disassembly with generative knowledge.
\newblock \emph{arXiv preprint arXiv:2501.01197}, 2025.

\bibitem[Kara et~al.(2026)Kara, Chen, Yang, Rehg, Chu, and
  Tran]{kara2025splitmerge}
Ozgur Kara, Yujia Chen, Ming-Hsuan Yang, James~M. Rehg, Wen-Sheng Chu, and
  Du~Tran.
\newblock Layer-aware video composition via split-then-merge.
\newblock In \emph{European Conference on Computer Vision (ECCV)}, volume 17028
  of \emph{Lecture Notes in Computer Science}, pp.\  110--130, 2026.
\newblock \doi{10.1007/978-3-032-37624-4_7}.

\bibitem[Kasten et~al.(2021)Kasten, Ofri, Wang, and Dekel]{kasten2021layered}
Yoni Kasten, Dolev Ofri, Oliver Wang, and Tali Dekel.
\newblock Layered neural atlases for consistent video editing.
\newblock \emph{ACM Transactions on Graphics}, 40\penalty0 (6), 2021.
\newblock \doi{10.1145/3478513.3480546}.

\bibitem[Ke et~al.(2022)Ke, Sun, Li, Yan, and Lau]{ke2022modnet}
Zhanghan Ke, Jiayu Sun, Kaican Li, Qiong Yan, and Rynson W.~H. Lau.
\newblock {MODNet}: Real-time trimap-free portrait matting via objective
  decomposition.
\newblock In \emph{AAAI Conference on Artificial Intelligence (AAAI)},
  volume~36, pp.\  1140--1147, 2022.
\newblock \doi{10.1609/aaai.v36i1.19999}.

\bibitem[Lee et~al.(2025)Lee, Lu, Rumbley, Geyer, Huang, Dekel, and
  Cole]{lee2025generativeomnimatte}
Yao-Chih Lee, Erika Lu, Sarah Rumbley, Michal Geyer, Jia-Bin Huang, Tali Dekel,
  and Forrester Cole.
\newblock Generative omnimatte: Learning to decompose video into layers.
\newblock In \emph{IEEE/CVF Conference on Computer Vision and Pattern
  Recognition (CVPR)}, pp.\  12522--12532, 2025.
\newblock \doi{10.1109/CVPR52734.2025.01168}.

\bibitem[Levin et~al.(2008)Levin, Lischinski, and Weiss]{levin2008closedform}
Anat Levin, Dani Lischinski, and Yair Weiss.
\newblock A closed-form solution to natural image matting.
\newblock \emph{IEEE Transactions on Pattern Analysis and Machine
  Intelligence}, 30\penalty0 (2):\penalty0 228--242, 2008.
\newblock \doi{10.1109/TPAMI.2007.1177}.

\bibitem[Li et~al.(2026{\natexlab{a}})Li, Zhang, Wang, Ma, Shi, Wang, Wan, Yin,
  Zhuge, Lu, and Jia]{li2025vfxmaster}
Baolu Li, Yiming Zhang, Qinghe Wang, Liqian Ma, Xiaoyu Shi, Xintao Wang,
  Pengfei Wan, Zhenfei Yin, Yunzhi Zhuge, Huchuan Lu, and Xu~Jia.
\newblock {VFXMaster}: Unlocking dynamic visual effect generation via
  in-context learning.
\newblock In \emph{ACM SIGGRAPH Conference Papers}, pp.\  1--9. ACM,
  2026{\natexlab{a}}.
\newblock \doi{10.1145/3799902.3811208}.

\bibitem[Li et~al.(2026{\natexlab{b}})Li, Cen, Zhao, Xin, Luo, Zhai, Zhang, and
  Liu]{li2025layert2v}
Guangzhao Li, Kangrui Cen, Baixuan Zhao, Yi~Xin, Siqi Luo, Guangtao Zhai, Lei
  Zhang, and Xiaohong Liu.
\newblock {LayerT2V}: A unified multi-layer video generation framework.
\newblock In \emph{International Conference on Machine Learning (ICML)},
  2026{\natexlab{b}}.
\newblock URL \url{https://layert2v.github.io/}.

\bibitem[Li et~al.(2024)Li, Jain, and Shi]{li2023mattinganything}
Jiachen Li, Jitesh Jain, and Humphrey Shi.
\newblock Matting anything.
\newblock In \emph{IEEE/CVF Conference on Computer Vision and Pattern
  Recognition (CVPR) Workshops}, pp.\  1775--1785, 2024.
\newblock \doi{10.1109/CVPRW63382.2024.00184}.

\bibitem[Li et~al.(2025)Li, Zhang, Liao, Qin, and Wang]{TransVDM}
Menghao Li, Zhenghao Zhang, Junchao Liao, Long Qin, and Weizhi Wang.
\newblock {TransVDM}: Motion-constrained video diffusion model for transparent
  video synthesis.
\newblock In \emph{IEEE International Conference on Acoustics, Speech and
  Signal Processing (ICASSP)}, pp.\  1--5, 2025.
\newblock \doi{10.1109/ICASSP49660.2025.10889873}.

\bibitem[Li et~al.(2026{\natexlab{c}})Li, Fan, and Yang]{li2026transnormal}
Mingwei Li, Hehe Fan, and Yi~Yang.
\newblock {TransNormal}: Dense visual semantics for diffusion-based transparent
  object normal estimation.
\newblock \emph{arXiv preprint arXiv:2602.00839}, 2026{\natexlab{c}}.
\newblock \doi{10.48550/arXiv.2602.00839}.

\bibitem[Li et~al.(2026{\natexlab{d}})Li, Yang, and Fan]{li2026transnormal2}
Mingwei Li, Yi~Yang, and Hehe Fan.
\newblock {TransNormal-2}: Geometry-grounded rectified flow with edge-aware
  decoding for precise normal estimation.
\newblock \emph{arXiv preprint arXiv:2609.06665}, 2026{\natexlab{d}}.
\newblock \doi{10.48550/arXiv.2609.06665}.

\bibitem[Li et~al.(2026{\natexlab{e}})Li, Qiao, Xu, Wang, Peng, and
  Li]{li2026visibilityrouted}
Zhe Li, Honghao Qiao, Zhixin Xu, Qijie Wang, Bo~Peng, and Dawei Li.
\newblock Alpha as an efficiency signal: Visibility-routed {RGBA}
  image-to-video generation.
\newblock \emph{arXiv preprint arXiv:2608.09355}, 2026{\natexlab{e}}.

\bibitem[{LightX2V Contributors}(2025)]{lightx2v}
{LightX2V Contributors}.
\newblock {LightX2V}: Light video generation inference framework, 2025.

\bibitem[Lim et~al.(2026)Lim, Oh, Huang, Yoon, Kim, and Lee]{lim2026videomama}
Sangbeom Lim, Seoung~Wug Oh, Jiahui Huang, Heeji Yoon, Seungryong Kim, and
  Joon-Young Lee.
\newblock {VideoMaMa}: Mask-guided video matting via generative prior.
\newblock In \emph{IEEE/CVF Conference on Computer Vision and Pattern
  Recognition (CVPR)}, pp.\  3845--3855, 2026.

\bibitem[Lin et~al.(2023)Lin, Gao, Huang, Kim, Wang, Zwicker, and
  Saraf]{lin2023omnimatterf}
Geng Lin, Chen Gao, Jia-Bin Huang, Changil Kim, Yipeng Wang, Matthias Zwicker,
  and Ayush Saraf.
\newblock {OmnimatteRF}: Robust omnimatte with {3D} background modeling.
\newblock In \emph{IEEE/CVF International Conference on Computer Vision
  (ICCV)}, pp.\  23471--23480, 2023.

\bibitem[Lin et~al.(2021)Lin, Ryabtsev, Sengupta, Curless, Seitz, and
  Kemelmacher-Shlizerman]{lin2021real}
Shanchuan Lin, Andrey Ryabtsev, Soumyadip Sengupta, Brian~L. Curless, Steven~M.
  Seitz, and Ira Kemelmacher-Shlizerman.
\newblock Real-time high-resolution background matting.
\newblock In \emph{IEEE/CVF Conference on Computer Vision and Pattern
  Recognition (CVPR)}, 2021.
\newblock \doi{10.1109/CVPR46437.2021.00865}.

\bibitem[Lin et~al.(2022)Lin, Yang, Saleemi, and Sengupta]{lin2022rvm}
Shanchuan Lin, Linjie Yang, Imran Saleemi, and Soumyadip Sengupta.
\newblock Robust high-resolution video matting with temporal guidance.
\newblock In \emph{IEEE/CVF Winter Conference on Applications of Computer
  Vision (WACV)}, 2022.
\newblock \doi{10.1109/WACV51458.2022.00319}.

\bibitem[Lipman et~al.(2023)Lipman, Chen, Ben-Hamu, Nickel, and
  Le]{lipman2023flow}
Yaron Lipman, Ricky T.~Q. Chen, Heli Ben-Hamu, Maximilian Nickel, and Matt Le.
\newblock Flow matching for generative modeling.
\newblock In \emph{International Conference on Learning Representations
  (ICLR)}, 2023.

\bibitem[Liu et~al.(2025{\natexlab{a}})Liu, Ma, Li, Chen, Liu, Li, Zhou, He,
  and Wu]{liu2025phantom}
Lijie Liu, Tianxiang Ma, Bingchuan Li, Zhuowei Chen, Jiawei Liu, Gen Li, Siyu
  Zhou, Qian He, and Xinglong Wu.
\newblock {Phantom}: Subject-consistent video generation via cross-modal
  alignment.
\newblock In \emph{IEEE/CVF International Conference on Computer Vision
  (ICCV)}, pp.\  14951--14961, 2025{\natexlab{a}}.
\newblock \doi{10.1109/ICCV51701.2025.01387}.

\bibitem[Liu et~al.(2024)Liu, Wang, Yin, Molchanov, Wang, Cheng, and
  Chen]{liu2024dora}
Shih-Yang Liu, Chien-Yi Wang, Hongxu Yin, Pavlo Molchanov, Yu-Chiang~Frank
  Wang, Kwang-Ting Cheng, and Min-Hung Chen.
\newblock {DoRA}: Weight-decomposed low-rank adaptation.
\newblock In \emph{International Conference on Machine Learning (ICML)}, volume
  235 of \emph{Proceedings of Machine Learning Research}, pp.\  32100--32121.
  PMLR, 2024.

\bibitem[Liu et~al.(2023)Liu, Gong, and Liu]{liu2023rectified}
Xingchao Liu, Chengyue Gong, and Qiang Liu.
\newblock Flow straight and fast: Learning to generate and transfer data with
  rectified flow.
\newblock In \emph{International Conference on Learning Representations
  (ICLR)}, 2023.

\bibitem[Liu et~al.(2025{\natexlab{b}})Liu, Zeng, Xue, Yang, Luo, Liu, and
  Guo]{liu2025vfxcreator}
Xinyu Liu, Ailing Zeng, Wei Xue, Harry Yang, Wenhan Luo, Qifeng Liu, and Yike
  Guo.
\newblock {VFX} creator: Animated visual effect generation with controllable
  diffusion transformer.
\newblock \emph{arXiv preprint arXiv:2502.05979}, 2025{\natexlab{b}}.

\bibitem[Lu et~al.(2021)Lu, Cole, Dekel, Zisserman, Freeman, and
  Rubinstein]{lu2021omnimatte}
Erika Lu, Forrester Cole, Tali Dekel, Andrew Zisserman, William~T. Freeman, and
  Michael Rubinstein.
\newblock Omnimatte: Associating objects and their effects in video.
\newblock In \emph{IEEE/CVF Conference on Computer Vision and Pattern
  Recognition (CVPR)}, 2021.
\newblock \doi{10.1109/CVPR46437.2021.00448}.

\bibitem[Mao et~al.(2026)Mao, Hao, Chen, Liu, Feng, Zhu, Wu, Chen, Wu, and
  Chu]{mao2025omnieffects}
Fangyuan Mao, Aiming Hao, Jintao Chen, Dongxia Liu, Xiaokun Feng, Jiashu Zhu,
  Meiqi Wu, Chubin Chen, Jiahong Wu, and Xiangxiang Chu.
\newblock {Omni-Effects}: Unified and spatially-controllable visual effects
  generation.
\newblock In \emph{AAAI Conference on Artificial Intelligence (AAAI)},
  volume~40, pp.\  7927--7935, 2026.
\newblock \doi{10.1609/aaai.v40i10.37737}.

\bibitem[Morita et~al.(2025)Morita, Frolov, Moser, Shirakawa, Watanabe, Dengel,
  and Zhou]{TKG-DM}
Ryugo Morita, Stanislav Frolov, Brian~Bernhard Moser, Takahiro Shirakawa,
  Ko~Watanabe, Andreas Dengel, and Jinjia Zhou.
\newblock {TKG-DM}: Training-free chroma key content generation diffusion
  model.
\newblock In \emph{IEEE/CVF Conference on Computer Vision and Pattern
  Recognition (CVPR)}, pp.\  13031--13040, 2025.
\newblock \doi{10.1109/CVPR52734.2025.01216}.

\bibitem[{OpenAI}(2026)]{openai2026gptimage25}
{OpenAI}.
\newblock Introducing {ChatGPT Images 2.5}, September 2026.
\newblock URL \url{https://openai.com/index/introducing-chatgpt-images-2-5/}.

\bibitem[Peebles \& Xie(2023)Peebles and Xie]{peebles2023dit}
William Peebles and Saining Xie.
\newblock Scalable diffusion models with transformers.
\newblock In \emph{IEEE/CVF International Conference on Computer Vision
  (ICCV)}, pp.\  4195--4205, 2023.

\bibitem[Podell et~al.(2024)Podell, English, Lacey, Blattmann, Dockhorn,
  M{\"u}ller, Penna, and Rombach]{podell2024sdxl}
Dustin Podell, Zion English, Kyle Lacey, Andreas Blattmann, Tim Dockhorn, Jonas
  M{\"u}ller, Joe Penna, and Robin Rombach.
\newblock {SDXL}: Improving latent diffusion models for high-resolution image
  synthesis.
\newblock In \emph{International Conference on Learning Representations
  (ICLR)}, 2024.

\bibitem[Porter \& Duff(1984)Porter and Duff]{porter1984compositing}
Thomas Porter and Tom Duff.
\newblock Compositing digital images.
\newblock In \emph{Proceedings of ACM SIGGRAPH}, pp.\  253--259, 1984.
\newblock \doi{10.1145/800031.808606}.

\bibitem[Pu et~al.(2025)Pu, Zhao, Tang, Yin, Ye, Yuan, Chen, Bao, Zhang, Wang,
  Liang, Wang, Li, Li, Lian, Huang, and Guo]{pu2025art}
Yifan Pu, Yiming Zhao, Zhicong Tang, Ruihong Yin, Haoxing Ye, Yuhui Yuan, Dong
  Chen, Jianmin Bao, Sirui Zhang, Yanbin Wang, Lin Liang, Lijuan Wang, Ji~Li,
  Xiu Li, Zhouhui Lian, Gao Huang, and Baining Guo.
\newblock {ART}: Anonymous region transformer for variable multi-layer
  transparent image generation.
\newblock In \emph{IEEE/CVF Conference on Computer Vision and Pattern
  Recognition (CVPR)}, pp.\  7952--7962, 2025.
\newblock \doi{10.1109/CVPR52734.2025.00745}.

\bibitem[Quattrini et~al.(2025)Quattrini, Pippi, Cascianelli, and
  Cucchiara]{quattrini2024alfie}
Fabio Quattrini, Vittorio Pippi, Silvia Cascianelli, and Rita Cucchiara.
\newblock {Alfie}: Democratising {RGBA} image generation with no \$\$\$.
\newblock In \emph{European Conference on Computer Vision (ECCV) Workshops},
  volume 15627 of \emph{Lecture Notes in Computer Science}, pp.\  38--55.
  Springer, 2025.
\newblock \doi{10.1007/978-3-031-92808-6_3}.

\bibitem[Samuel et~al.(2025)Samuel, Levy, Darshan, Chechik, and
  Ben-Ari]{samuel2025omnimattezero}
Dvir Samuel, Matan Levy, Nir Darshan, Gal Chechik, and Rami Ben-Ari.
\newblock {OmnimatteZero}: Fast training-free omnimatte with pre-trained video
  diffusion models.
\newblock In \emph{ACM SIGGRAPH Asia Conference Papers}, pp.\  1--11, 2025.
\newblock \doi{10.1145/3757377.3763917}.

\bibitem[Sengupta et~al.(2020)Sengupta, Jayaram, Curless, Seitz, and
  Kemelmacher-Shlizerman]{sengupta2020background}
Soumyadip Sengupta, Vivek Jayaram, Brian Curless, Steven~M. Seitz, and Ira
  Kemelmacher-Shlizerman.
\newblock Background matting: The world is your green screen.
\newblock In \emph{IEEE/CVF Conference on Computer Vision and Pattern
  Recognition (CVPR)}, 2020.
\newblock \doi{10.1109/CVPR42600.2020.00236}.

\bibitem[Shen et~al.(2026)Shen, Jie, Liu, and Ding]{shen2026sam2matting}
Ruiqi Shen, Guangquan Jie, Chang Liu, and Henghui Ding.
\newblock {SAM2Matting}: Generalized image and video matting.
\newblock In \emph{European Conference on Computer Vision (ECCV)}, pp.\
  295--313, 2026.
\newblock \doi{10.1007/978-3-032-37132-4_17}.

\bibitem[Sinha et~al.(2024)Sinha, Sun, Kalia, Casanova, Blanchard, Yan, Zhang,
  Nelli, Chen, Shah, Yu, Singh, Ramchandani, Sanjabi, Gupta, Bearman, and
  Mahajan]{sinha2023texttosticker}
Animesh Sinha, Bo~Sun, Anmol Kalia, Arantxa Casanova, Elliot Blanchard, David
  Yan, Winnie Zhang, Tony Nelli, Jiahui Chen, Hardik Shah, Licheng Yu,
  Mitesh~Kumar Singh, Ankit Ramchandani, Maziar Sanjabi, Sonal Gupta, Amy
  Bearman, and Dhruv Mahajan.
\newblock Text-to-sticker: Style tailoring latent diffusion models for human
  expression.
\newblock In \emph{European Conference on Computer Vision (ECCV)}, volume 15128
  of \emph{Lecture Notes in Computer Science}, pp.\  36--52. Springer Nature
  Switzerland, 2024.
\newblock \doi{10.1007/978-3-031-72897-6_3}.

\bibitem[Smith \& Blinn(1996)Smith and Blinn]{smith1996bluescreen}
Alvy~Ray Smith and James~F. Blinn.
\newblock Blue screen matting.
\newblock In \emph{Proceedings of ACM SIGGRAPH}, pp.\  259--268, 1996.
\newblock \doi{10.1145/237170.237263}.

\bibitem[Sun et~al.(2021)Sun, Wang, Gu, Tang, and Tai]{sun2021deepvideomatting}
Yanan Sun, Guanzhi Wang, Qiao Gu, Chi-Keung Tang, and Yu-Wing Tai.
\newblock Deep video matting via spatio-temporal alignment and aggregation.
\newblock In \emph{IEEE/CVF Conference on Computer Vision and Pattern
  Recognition (CVPR)}, pp.\  6975--6984, 2021.
\newblock \doi{10.1109/CVPR46437.2021.00690}.

\bibitem[Tu et~al.(2025)Tu, Luo, Chen, Ji, Bai, and Zhao]{tu2025videoanydoor}
Yuanpeng Tu, Hao Luo, Xi~Chen, Sihui Ji, Xiang Bai, and Hengshuang Zhao.
\newblock {VideoAnydoor}: High-fidelity video object insertion with precise
  motion control.
\newblock In \emph{ACM SIGGRAPH Conference Papers}, pp.\  1--11. ACM, 2025.
\newblock \doi{10.1145/3721238.3730647}.

\bibitem[Tudosiu et~al.(2024)Tudosiu, Yang, Zhang, Chen, McDonagh, Lampouras,
  Iacobacci, and Parisot]{tudosiu2024mulan}
Petru-Daniel Tudosiu, Yongxin Yang, Shifeng Zhang, Fei Chen, Steven McDonagh,
  Gerasimos Lampouras, Ignacio Iacobacci, and Sarah Parisot.
\newblock {MULAN}: A multi layer annotated dataset for controllable
  text-to-image generation.
\newblock In \emph{IEEE/CVF Conference on Computer Vision and Pattern
  Recognition (CVPR)}, pp.\  22413--22422, 2024.
\newblock \doi{10.1109/CVPR52733.2024.02115}.

\bibitem[{Wan Team} et~al.(2025){Wan Team}, Wang, Ai, Wen, Mao, Xie, Chen, Yu,
  Zhao, Yang, Zeng, Wang, Zhang, Zhou, Wang, Chen, Zhu, Zhao, Yan, Huang, Feng,
  Zhang, Li, Wu, Chu, Feng, Zhang, Sun, Fang, Wang, Gui, Weng, Shen, Lin, Wang,
  Wang, Zhou, Wang, Shen, Yu, Shi, Huang, Xu, Kou, Lv, Li, Liu, Wang, Zhang,
  Huang, Li, Wu, Liu, Pan, Zheng, Hong, Shi, Feng, Jiang, Han, Wu, and
  Liu]{wan2025wan}
{Wan Team}, Ang Wang, Baole Ai, Bin Wen, Chaojie Mao, Chen-Wei Xie, Di~Chen,
  Feiwu Yu, Haiming Zhao, Jianxiao Yang, Jianyuan Zeng, Jiayu Wang, Jingfeng
  Zhang, Jingren Zhou, Jinkai Wang, Jixuan Chen, Kai Zhu, Kang Zhao, Keyu Yan,
  Lianghua Huang, Mengyang Feng, Ningyi Zhang, Pandeng Li, Pingyu Wu, Ruihang
  Chu, Ruili Feng, Shiwei Zhang, Siyang Sun, Tao Fang, Tianxing Wang, Tianyi
  Gui, Tingyu Weng, Tong Shen, Wei Lin, Wei Wang, Wei Wang, Wenmeng Zhou, Wente
  Wang, Wenting Shen, Wenyuan Yu, Xianzhong Shi, Xiaoming Huang, Xin Xu, Yan
  Kou, Yangyu Lv, Yifei Li, Yijing Liu, Yiming Wang, Yingya Zhang, Yitong
  Huang, Yong Li, You Wu, Yu~Liu, Yulin Pan, Yun Zheng, Yuntao Hong, Yupeng
  Shi, Yutong Feng, Zeyinzi Jiang, Zhen Han, Zhi-Fan Wu, and Ziyu Liu.
\newblock {Wan}: Open and advanced large-scale video generative models.
\newblock \emph{arXiv preprint arXiv:2503.20314}, 2025.
\newblock \doi{10.48550/arXiv.2503.20314}.

\bibitem[Wang et~al.(2025{\natexlab{a}})Wang, Li, Chen, Wang, Zhang, Zhang,
  Lin, and Chen]{wang2025transpixeler}
Luozhou Wang, Yijun Li, Zhifei Chen, Jui-Hsien Wang, Zhifei Zhang, He~Zhang,
  Zhe Lin, and Ying-Cong Chen.
\newblock {TransPixeler}: Advancing text-to-video generation with transparency.
\newblock In \emph{IEEE/CVF Conference on Computer Vision and Pattern
  Recognition (CVPR)}, pp.\  18229--18239, 2025{\natexlab{a}}.
\newblock \doi{10.1109/CVPR52734.2025.01699}.

\bibitem[Wang et~al.(2004)Wang, Bovik, Sheikh, and Simoncelli]{wang2004ssim}
Zhou Wang, Alan~C. Bovik, Hamid~R. Sheikh, and Eero~P. Simoncelli.
\newblock Image quality assessment: From error visibility to structural
  similarity.
\newblock \emph{IEEE Transactions on Image Processing}, 13\penalty0
  (4):\penalty0 600--612, 2004.
\newblock \doi{10.1109/TIP.2003.819861}.

\bibitem[Wang et~al.(2025{\natexlab{b}})Wang, Yu, Zhan, and Yuan]{alphavae}
Zile Wang, Hao Yu, Jiabo Zhan, and Chun Yuan.
\newblock {AlphaVAE}: Unified end-to-end {RGBA} image reconstruction and
  generation with alpha-aware representation learning.
\newblock \emph{arXiv preprint arXiv:2507.09308}, 2025{\natexlab{b}}.

\bibitem[Xing et~al.(2024)Xing, Xia, Zhang, Chen, Yu, Liu, Liu, Wang, Shan, and
  Wong]{xing2023dynamicrafter}
Jinbo Xing, Menghan Xia, Yong Zhang, Haoxin Chen, Wangbo Yu, Hanyuan Liu,
  Gongye Liu, Xintao Wang, Ying Shan, and Tien-Tsin Wong.
\newblock {DynamiCrafter}: Animating open-domain images with video diffusion
  priors.
\newblock In \emph{European Conference on Computer Vision (ECCV)}, volume 15104
  of \emph{Lecture Notes in Computer Science}, pp.\  399--417, 2024.
\newblock \doi{10.1007/978-3-031-72952-2_23}.

\bibitem[Xu et~al.(2017)Xu, Price, Cohen, and Huang]{xu2017deep}
Ning Xu, Brian Price, Scott Cohen, and Thomas Huang.
\newblock Deep image matting.
\newblock In \emph{IEEE Conference on Computer Vision and Pattern Recognition
  (CVPR)}, 2017.
\newblock \doi{10.1109/CVPR.2017.41}.

\bibitem[Yan et~al.(2024)Yan, Zhang, Zhang, Kalia, Wang, Ramchandani, Liu,
  Pumarola, Schoenfeld, Blanchard, Narni, Luo, Chen, Pang, Thabet, Vajda,
  Bearman, and Yu]{yan2024animatedstickers}
David Yan, Winnie Zhang, Luxin Zhang, Anmol Kalia, Dingkang Wang, Ankit
  Ramchandani, Miao Liu, Albert Pumarola, Edgar Schoenfeld, Elliot Blanchard,
  Krishna Narni, Yaqiao Luo, Lawrence Chen, Guan Pang, Ali Thabet, Peter Vajda,
  Amy Bearman, and Licheng Yu.
\newblock Animated stickers: Bringing stickers to life with video diffusion.
\newblock \emph{arXiv preprint arXiv:2402.06088}, 2024.

\bibitem[Yang et~al.(2025{\natexlab{a}})Yang, Liu, Li, Kim, Pakhomov, Ren,
  Zhang, Lin, Xie, and Zhou]{yang2025generative}
Jinrui Yang, Qing Liu, Yijun Li, Soo~Ye Kim, Daniil Pakhomov, Mengwei Ren,
  Jianming Zhang, Zhe Lin, Cihang Xie, and Yuyin Zhou.
\newblock Generative image layer decomposition with visual effects.
\newblock In \emph{IEEE/CVF Conference on Computer Vision and Pattern
  Recognition (CVPR)}, pp.\  7643--7653, 2025{\natexlab{a}}.
\newblock \doi{10.1109/CVPR52734.2025.00716}.

\bibitem[Yang et~al.(2025{\natexlab{b}})Yang, Zhou, Zhao, Tao, and
  Loy]{MatAnyone}
Peiqing Yang, Shangchen Zhou, Jixin Zhao, Qingyi Tao, and Chen~Change Loy.
\newblock {MatAnyone}: Stable video matting with consistent memory propagation.
\newblock In \emph{IEEE/CVF Conference on Computer Vision and Pattern
  Recognition (CVPR)}, pp.\  7299--7308, 2025{\natexlab{b}}.
\newblock \doi{10.1109/CVPR52734.2025.00684}.

\bibitem[Yang et~al.(2026{\natexlab{a}})Yang, Zhou, Hao, and
  Tao]{yang2025matanyone2}
Peiqing Yang, Shangchen Zhou, Kai Hao, and Qingyi Tao.
\newblock {MatAnyone} 2: Scaling video matting via a learned quality evaluator.
\newblock In \emph{IEEE/CVF Conference on Computer Vision and Pattern
  Recognition (CVPR)}, pp.\  37476--37485, 2026{\natexlab{a}}.

\bibitem[Yang et~al.(2026{\natexlab{b}})Yang, Li, Cun, Wang, Li, Shan, and
  Zhang]{yang2025gencompositor}
Shuzhou Yang, Xiaoyu Li, Xiaodong Cun, Guangzhi Wang, Lingen Li, Ying Shan, and
  Jian Zhang.
\newblock {GenCompositor}: Generative video compositing with diffusion
  transformer.
\newblock In \emph{International Conference on Learning Representations
  (ICLR)}, pp.\  65477--65501, 2026{\natexlab{b}}.

\bibitem[Yang et~al.(2025{\natexlab{c}})Yang, Teng, Zheng, Ding, Huang, Xu,
  Yang, Hong, Zhang, Feng, Yin, Zhang, Wang, Cheng, Xu, Gu, Dong, and
  Tang]{cogvideox}
Zhuoyi Yang, Jiayan Teng, Wendi Zheng, Ming Ding, Shiyu Huang, Jiazheng Xu,
  Yuanming Yang, Wenyi Hong, Xiaohan Zhang, Guanyu Feng, Da~Yin, Yuxuan Zhang,
  Weihan Wang, Yean Cheng, Bin Xu, Xiaotao Gu, Yuxiao Dong, and Jie Tang.
\newblock {CogVideoX}: Text-to-video diffusion models with an expert
  transformer.
\newblock In \emph{International Conference on Learning Representations
  (ICLR)}, 2025{\natexlab{c}}.

\bibitem[Yao et~al.(2024)Yao, Wang, Yang, and Wang]{yao2024vitmatte}
Jingfeng Yao, Xinggang Wang, Shusheng Yang, and Baoyuan Wang.
\newblock {ViTMatte}: Boosting image matting with pre-trained plain vision
  transformers.
\newblock \emph{Information Fusion}, 103:\penalty0 102091, 2024.
\newblock \doi{10.1016/j.inffus.2023.102091}.

\bibitem[Yin et~al.(2026)Yin, Zhang, Tang, Gao, Xu, Yan, Li, Chen, Chen, Shum,
  Ni, Lin, and Wu]{yin2025qwenimagelayered}
Shengming Yin, Zekai Zhang, Zecheng Tang, Kaiyuan Gao, Xiao Xu, Kun Yan, Jiahao
  Li, Yilei Chen, Yuxiang Chen, Heung-Yeung Shum, Lionel~M. Ni, Junyang Lin,
  and Chenfei Wu.
\newblock {Qwen-Image-Layered}: Towards inherent editability via layer
  decomposition.
\newblock In \emph{IEEE/CVF Conference on Computer Vision and Pattern
  Recognition (CVPR)}, pp.\  16196--16205, 2026.

\bibitem[Yuan et~al.(2025{\natexlab{a}})Yuan, Huang, He, Ge, Shi, Chen, Luo,
  and Yuan]{yuan2024consisid}
Shenghai Yuan, Jinfa Huang, Xianyi He, Yunyang Ge, Yujun Shi, Liuhan Chen,
  Jiebo Luo, and Li~Yuan.
\newblock Identity-preserving text-to-video generation by frequency
  decomposition.
\newblock In \emph{IEEE/CVF Conference on Computer Vision and Pattern
  Recognition (CVPR)}, pp.\  12978--12988, 2025{\natexlab{a}}.
\newblock \doi{10.1109/CVPR52734.2025.01211}.

\bibitem[Yuan et~al.(2025{\natexlab{b}})Yuan, Zhang, Deng, Zhu, Zhou, and
  Zhang]{yuan2024vsd2m}
Zhiqiang Yuan, Jiapei Zhang, Ying Deng, Yeshuang Zhu, Jie Zhou, and Jinchao
  Zhang.
\newblock {VSD2M}: Large-scale vision-language sticker dataset for multi-frame
  animated sticker generation.
\newblock In \emph{IEEE International Conference on Multimedia and Expo
  (ICME)}, pp.\  1--6, 2025{\natexlab{b}}.
\newblock \doi{10.1109/ICME59968.2025.11209368}.

\bibitem[Yuan et~al.(2025{\natexlab{c}})Yuan, Zhang, Luo, Deng, Zhang, Jia,
  Zhang, and Zhou]{yuan2025rdtf}
Zhiqiang Yuan, Ting Zhang, Peixiang Luo, Ying Deng, Jiapei Zhang, Zexi Jia,
  Jinchao Zhang, and Jie Zhou.
\newblock {RDTF}: Resource-efficient dual-mask training framework for
  multi-frame animated sticker generation.
\newblock \emph{arXiv preprint arXiv:2503.17735}, 2025{\natexlab{c}}.

\bibitem[Zhang et~al.(2026)Zhang, Zhou, Tang, He, Li, Wang, Sanyal, Liu,
  Atliha, Xiang, Xu, and G{\"u}nel]{zhang2026transtext}
Fei Zhang, Zijian Zhou, Bohao Tang, Sen He, Hang Li, Zhe Wang, Soubhik Sanyal,
  Pengfei Liu, Viktar Atliha, Tao Xiang, Mengmeng Xu, and Semih G{\"u}nel.
\newblock {TransText}: Alpha-as-{RGB} representation for transparent text
  animation.
\newblock In \emph{ACM International Conference on Multimedia (MM)}, 2026.

\bibitem[Zhang \& Agrawala(2024)Zhang and Agrawala]{LayerDiffuse}
Lvmin Zhang and Maneesh Agrawala.
\newblock Transparent image layer diffusion using latent transparency.
\newblock \emph{ACM Transactions on Graphics}, 43\penalty0 (4):\penalty0
  100:1--100:15, 2024.
\newblock \doi{10.1145/3658150}.

\bibitem[Zhang et~al.(2018)Zhang, Isola, Efros, Shechtman, and
  Wang]{zhang2018lpips}
Richard Zhang, Phillip Isola, Alexei~A. Efros, Eli Shechtman, and Oliver Wang.
\newblock The unreasonable effectiveness of deep features as a perceptual
  metric.
\newblock In \emph{IEEE/CVF Conference on Computer Vision and Pattern
  Recognition (CVPR)}, pp.\  586--595, 2018.
\newblock \doi{10.1109/CVPR.2018.00068}.

\bibitem[Zhang et~al.(2025)Zhang, Yuan, Zhu, Zhou, and Zhang]{ILDiff}
Ting Zhang, Zhiqiang Yuan, Yeshuang Zhu, Jie Zhou, and Jinchao Zhang.
\newblock {ILDiff}: Generate transparent animated stickers by implicit layout
  distillation.
\newblock In \emph{IEEE International Conference on Acoustics, Speech and
  Signal Processing (ICASSP)}, pp.\  1--5, 2025.
\newblock \doi{10.1109/ICASSP49660.2025.10888420}.

\bibitem[Zhang et~al.(2023)Zhang, Zhao, Lu, and Chien]{zhang2023text2layer}
Xinyang Zhang, Wentian Zhao, Xin Lu, and Jeff Chien.
\newblock {Text2Layer}: Layered image generation using latent diffusion model.
\newblock \emph{arXiv preprint arXiv:2307.09781}, 2023.

\bibitem[Zhang et~al.(2021)Zhang, Wang, Cui, Ren, Xie, Hua, Bao, Huang, and
  Xu]{zhang2021tcvom}
Yunke Zhang, Chi Wang, Miaomiao Cui, Peiran Ren, Xuansong Xie, Xian-sheng Hua,
  Hujun Bao, Qixing Huang, and Weiwei Xu.
\newblock Attention-guided temporally coherent video object matting.
\newblock In \emph{ACM International Conference on Multimedia (MM)}, pp.\
  5128--5137, 2021.
\newblock \doi{10.1145/3474085.3475623}.

\bibitem[Zhou et~al.(2025)Zhou, Li, Yang, and Yang]{zhou2025dreamrenderer}
Dewei Zhou, Mingwei Li, Zongxin Yang, and Yi~Yang.
\newblock {DreamRenderer}: Taming multi-instance attribute control in
  large-scale text-to-image models.
\newblock In \emph{IEEE/CVF International Conference on Computer Vision
  (ICCV)}, 2025.

\bibitem[Zhou et~al.(2026)Zhou, Li, Yang, Lu, Xu, Wang, Huang, and
  Yang]{zhou2026bidedpo}
Dewei Zhou, Mingwei Li, Zongxin Yang, Yu~Lu, Yunqiu Xu, Zhizhong Wang, Zeyi
  Huang, and Yi~Yang.
\newblock {BideDPO}: Conditional image generation with simultaneous text and
  condition alignment.
\newblock In \emph{International Conference on Learning Representations
  (ICLR)}, 2026.

\bibitem[Zhuang et~al.(2025)Zhuang, Huang, Yang, Zhang, Wang, Fu, Sun, Zha, Li,
  and Wang]{zhuang2025getinvideo}
Shaobin Zhuang, Zhipeng Huang, Binxin Yang, Ying Zhang, Fangyikang Wang,
  Canmiao Fu, Chong Sun, Zheng-Jun Zha, Chen Li, and Yali Wang.
\newblock Get in video: Add anything you want to the video.
\newblock \emph{arXiv preprint arXiv:2503.06268}, 2025.

\end{thebibliography}

\end{document}